\documentclass[10pt,twocolumn,letterpaper]{article}

\usepackage[pagenumbers]{cvpr} %

\usepackage{cuted} %

\usepackage{currfile} %

\usepackage{caption} %

\usepackage{booktabs}
\usepackage{subcaption}

\newcommand{\ours}{\textsc{Dr.Agent}}

\usepackage{tikz}
\usetikzlibrary{positioning,arrows.meta,fit,backgrounds,calc}
\definecolor{agentfill}{RGB}{232,240,254}\definecolor{agentdraw}{RGB}{66,110,190}
\definecolor{renderfill}{RGB}{254,240,226}\definecolor{renderdraw}{RGB}{214,120,40}
\newlength{\cmpw}

\usepackage{pifont}

\usepackage{colortbl}
\newcommand{\best}[1]{\cellcolor{red!22}#1}
\newcommand{\second}[1]{\cellcolor{orange!22}#1}

\usepackage{listings,tabularx,booktabs,float}
\definecolor{cvprblue}{rgb}{0.21,0.49,0.74}
\usepackage[pagebackref,breaklinks,colorlinks,allcolors=cvprblue]{hyperref}

\def\confName{CVPR}
\def\confYear{2027}

\title{\ours: Agentic Scene Reconstruction Using Differentiable Rendering}

\author{
Peiyu Xu$^{1}$ \quad Lifan Wu$^{2}$ \quad Bowen Xue$^{2}$ \quad Milo\v{s} Ha\v{s}an$^{2}$ \quad Shuang Zhao$^{1}$\\
$^{1}$University of Illinois Urbana-Champaign \qquad $^{2}$NVIDIA Research\\
{\tt\small \{peiyuxu3, shzhao\}@illinois.edu \qquad \{lifanw, bowenx, mhasan\}@nvidia.com}
}

\begin{document}
\maketitle
\begin{strip}
\centering
\includegraphics[width=\textwidth]{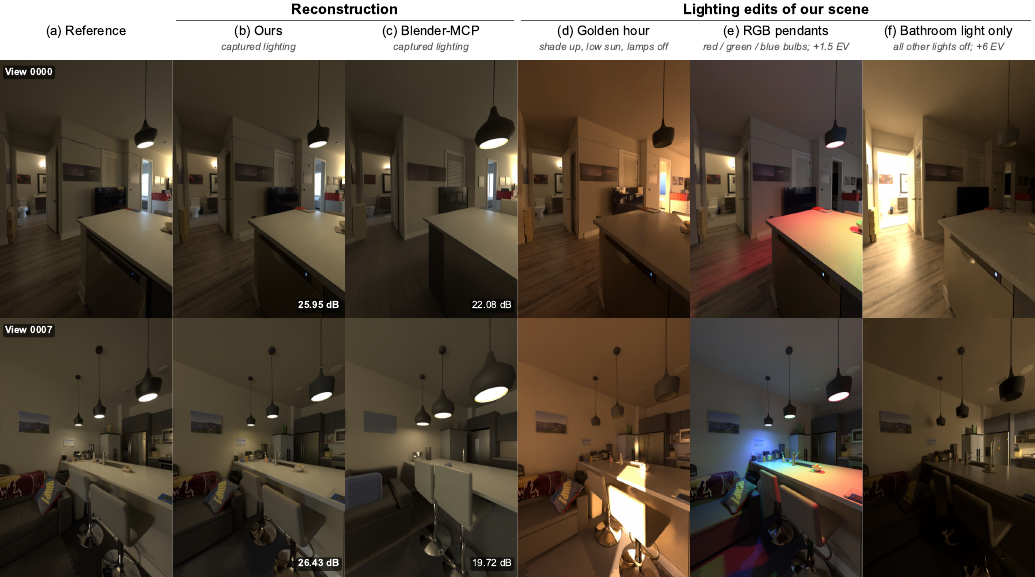}
\captionsetup{hypcap=false}
\captionof{figure}{From ten photos of an apartment, \ours{} builds one physically based, fully editable scene. (a)~Reference photos. (b)~Our reconstruction under the captured lighting and (c)~the Blender-MCP baseline~\cite{Ahuja:2025:BlenderMCP}, which uses the same agent, budget, and input but builds the scene in Blender without differentiable rendering (corner: PSNR against the reference). (d)--(f)~Relighting our scene: (d)~a low sun through the window, (e)~colored pendant bulbs, shown with +1.5\,EV, and (f)~every light off except the bathroom's, shown with +6\,EV.}
\captionsetup{hypcap=true}
\label{fig:\currfilebase}%
\end{strip}

\begin{abstract}
Editable and re-renderable reconstructions of real scenes are needed for simulation, augmented reality, and the training of 3D generative models. Such a reconstruction involves two kinds of decisions: (1) discrete structural choices, such as how each object is represented and which material model it uses, and (2) continuous parameters, such as object poses and material parameters. Vision-language agents make the structural choices well, but they can tune continuous parameters only by inspecting rendered images, which is inefficient. Differentiable rendering fits continuous parameters precisely but cannot change the structure, and it requires carefully chosen initializations and hyperparameters. We present \ours, a reconstruction framework that combines the two techniques with a clear division of labor. Agents write and revise a scene program of shapes, materials, lights, and cameras, while a differentiable path tracer fits its continuous parameters and tells the agents what to revise. The agents also choose the initialization and optimization settings of each fit, rather than relying on per-scene manual tuning. On phone-video indoor tours and public DSLR captures, our reconstructions match held-out photos more closely than those from other methods that produce editable scenes, have the lowest Chamfer distance to the laser scan where one exists, and can be relit and edited like any path-traced scene.
\end{abstract}

\section{Introduction}
\label{sec:intro}
Simulation, augmented reality, and training of 3D generative models would benefit from \emph{editable} 3D scenes that are reconstructed from the real world: meshes with physically based materials and explicit lights, the representation that renderers, simulators, and content-creation tools use directly.
Radiance fields~\cite{Mildenhall:2020:NeRF,Kerbl:2023:3DGS} and their relightable variants~\cite{Zhang:2021:NeRFactor,Liang:2024:GSIR,Gao:2024:R3DG} reproduce the captured views, but they are not easily usable by those applications.

Vision-language model (VLM) agents offer a new route: an agent can build a scene in a content-creation tool through code, look at the rendered images, and revise it~\cite{Hu:2024:SceneCraft,Huang:2024:BlenderAlchemy,Ahuja:2025:BlenderMCP}. 
Recent \emph{agentic reconstruction} pipelines apply this loop to real captures~\cite{Yin:2026:VIGA,Luo:2026:SceneRig,Xie:2026:CoDimRecon,Wu:2026:GATOR,Shi:2026:AGILE}.
Agents are good at \emph{structure}: they recognize objects, choose how to represent each one, and notice what looks wrong.
However, they struggle to set thousands of coupled continuous parameters by ``eye'': an image difference rarely reveals its cause, so reproducing the photos accurately would take too many rounds of trial and error.
Differentiable rendering~\cite{Li:2018:DMC,Zhang:2020:PSDR} has the opposite strengths: it gives the gradient of the image error with respect to every parameter at once, including the scene elements that are not directly visible, such as a light seen only through the surfaces it illuminates.
But the optimization needs the right structure and a good initialization to start from, and per-scene hand tuning to stay on track~\cite{Azinovic:2019:IPT,Nicolet:2021:LargeStep}.

\begin{figure}[t]
\centering
\begin{tikzpicture}[
font=\scriptsize,
>={Stealth[length=1.6mm]},
grad/.style={->, line width=0.7pt, draw=renderdraw},
jump/.style={->, line width=0.7pt, draw=agentdraw, dashed},
dot/.style={circle, fill=renderdraw, inner sep=0pt, minimum size=3pt},
curve/.style={line width=0.6pt, draw=gray!55!black},
side/.style={draw, rounded corners=2pt, align=left, inner sep=2pt, text width=30.5mm, font=\scriptsize},
lab/.style={font=\fontsize{6}{7}\selectfont\itshape, text=gray!40!black, align=center, inner sep=1pt},
]
\begin{scope}[xshift=-0.30cm, x=1.1732cm, y=0.80cm]
\draw[->, gray!60!black, line width=0.4pt] (0,0) -- (6.35,0) node[below left, font=\scriptsize, text=gray!40!black] {continuous parameters $\theta$};
\draw[->, gray!60!black, line width=0.4pt] (0,0) -- (0,3.05) node[above right, font=\scriptsize, text=gray!40!black, inner sep=1pt] {image loss};
\draw[curve] plot[domain=0.2:2.6, samples=40, smooth] (\x, {2.05+0.40*(\x-1.4)^2});
\draw[curve] plot[domain=1.85:4.25, samples=40, smooth] (\x, {1.20+0.40*(\x-3.05)^2});
\draw[curve] plot[domain=3.5:6.05, samples=40, smooth] (\x, {0.30+0.40*(\x-4.8)^2});
\node[text=gray!40!black, anchor=south] at (0.75, 2.62) {structure 1};
\node[text=gray!40!black, anchor=north west, inner sep=1pt] at (4.18, 1.65) {structure 2};
\node[text=gray!40!black, anchor=south] at (5.75, 0.90) {structure 3};
\foreach \a/\b/\m/\c in {0.35/0.80/1.4/2.05, 0.80/1.17/1.4/2.05, 1.17/1.36/1.4/2.05,
                         2.25/2.62/3.05/1.20, 2.62/2.90/3.05/1.20, 2.90/3.02/3.05/1.20,
                         3.95/4.35/4.8/0.30, 4.35/4.62/4.8/0.30, 4.62/4.76/4.8/0.30}{
  \draw[grad] (\a, {\c+0.40*(\a-\m)^2}) -- (\b, {\c+0.40*(\b-\m)^2});
}
\foreach \x/\m/\c in {0.35/1.4/2.05, 2.25/3.05/1.20, 3.95/4.8/0.30}{
  \node[dot] at (\x, {\c+0.40*(\x-\m)^2}) {};
}
\draw[jump] (1.42, 2.02) to[out=10, in=120] (2.23, 1.50);
\draw[jump] (3.07, 1.17) to[out=10, in=120] (3.93, 0.62);
\node[text=agentdraw, align=center, anchor=west, inner sep=1pt] at (2.35, 2.10) {agent revises structure\\[-1pt](discrete)};
\node[text=renderdraw, align=center, anchor=north, inner sep=1pt] at (2.35, 1.12) {gradient-based fit\\[-1pt](continuous)};
\node[font=\small, anchor=north east, xshift=-1mm] at (0, 3.1) {(a)};
\end{scope}

\node[side, fill=agentfill, draw=agentdraw, anchor=north west] (ag) at (-0.30, -0.70)
{\textbf{Agent: discrete}\\[1pt]
$\bullet$ add a lamp over the table\\
$\bullet$ give the chair four legs\\
$\bullet$ make the table top wood\\
$\bullet$ refit the chair next};
\node[side, text width=29.5mm, fill=renderfill, draw=renderdraw, anchor=north east] (dr) at (7.15, -0.70)
{\textbf{Gradients: continuous}\\[1pt]
$\bullet$ lamp power and color\\
$\bullet$ chair position, leg length\\
$\bullet$ wood color and gloss};
\node[font=\small, anchor=north east, xshift=-1mm] at (-0.30, -0.70) {(b)};
\coordinate (au) at ([yshift=2mm]ag.east);
\coordinate (ad) at ([yshift=-2mm]ag.east);
\draw[->, line width=0.6pt, draw=gray!60!black] (au) -- node[lab, above] {structure,\\[-2pt]initial\\[-2pt]values} (au -| dr.west);
\draw[->, line width=0.6pt, draw=gray!60!black] (ad -| dr.west) -- node[lab, below] {residuals,\\[-2pt]gradients,\\[-1.5pt]feedback} (ad);
\end{tikzpicture}
\caption{
Division of labor. (a)~A scene program (\cref{sec:overview}) has a discrete structure and continuous parameters. Gradients from the differentiable path tracer (orange arrows) fit the continuous parameters of a given structure but cannot change the structure itself. When a fit stalls, the agent revises the structure (blue dashed arrows) and restarts the fit from the values found so far. (b)~What each side is responsible for, and what they exchange.
}
\label{fig:concept}
\end{figure}
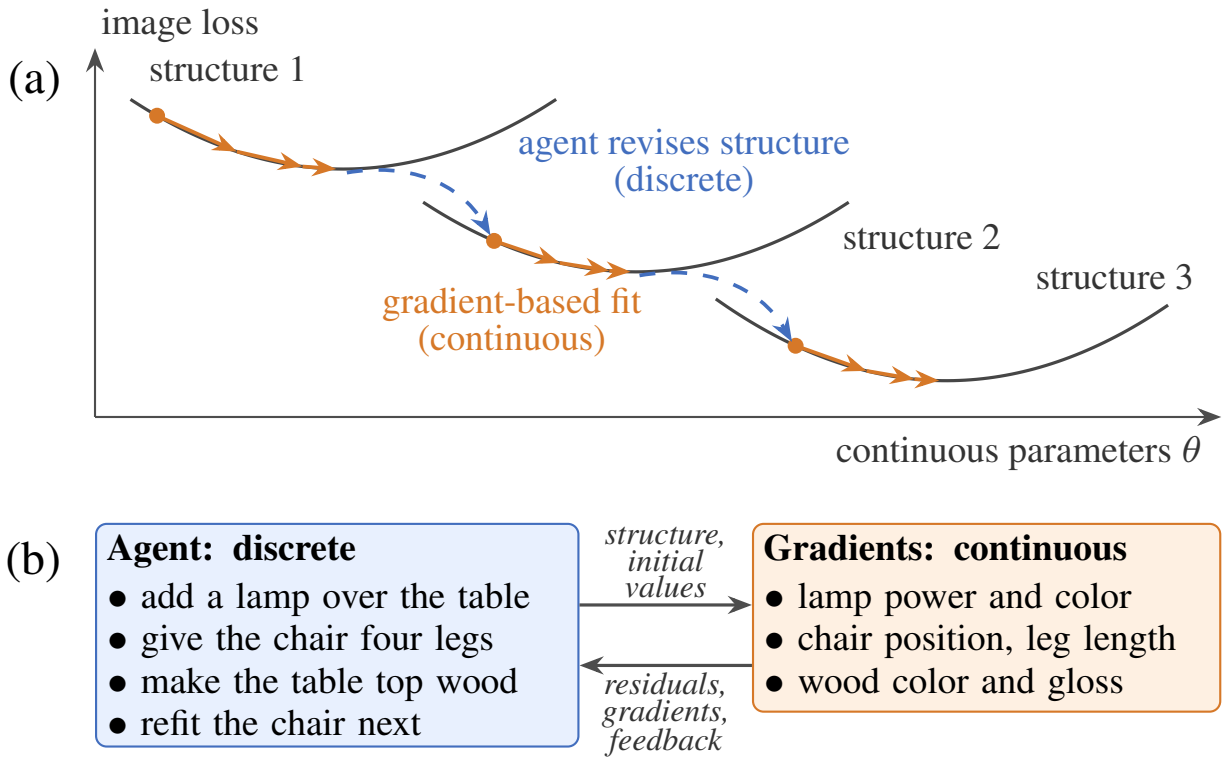

We present a reconstruction framework, \ours{} (short for Differentiable Rendering Agent), that combines the two with a clear division of labor (\cref{fig:concept}). The agents write a \emph{scene program}, a description of the scene's objects, materials, lights, and cameras whose structure is discrete and whose parameters are continuous.
The agent makes the discrete decisions (e.g., what the scene contains and how each scene element is represented), and a differentiable path tracer fits the continuous parameters.
Each fit returns not only a loss but also residual maps, gradients, and \emph{template feedback} (e.g., parameters stuck at their bounds and regions the current structure cannot explain), from which the agent decides whether to keep optimizing or revise the structure. Our contributions are:
\begin{itemize}
\item an \textbf{agentic inverse-rendering framework for indoor scenes} in which VLM agents author and revise a scene program, a differentiable path tracer fits its continuous parameters through this interface, and a reviewer agent gates every change (\cref{sec:overview});
\item an \textbf{agent-authorable, fully differentiable scene representation} that consists of shape and shader programs written as Blender node graphs, physically based materials, grouped lights, and a camera model (\cref{sec:components}).
\end{itemize}

On phone-video tours of real indoor scenes and on public DSLR captures, \ours{} is the most faithful to held-out photos among methods that produce editable scenes (\cref{fig:teaser}(b)), and its reconstructions can be edited and re-rendered like any path-traced scene (\cref{fig:teaser}(d)--(f)). Removing differentiable rendering from the pipeline causes a large drop in quality (\cref{sec:ablation}).

\section{Related Work}
\label{sec:related}

\paragraph{Scene reconstruction from captures.} Existing methods turn captures into a 3D scene by optimizing a per-scene representation or by predicting meshes with a generative model. Neural radiance fields~\cite{Mildenhall:2020:NeRF} and 3D Gaussian splatting~\cite{Kerbl:2023:3DGS} reproduce the captured views well, and their relightable variants factor the lighting out of the appearance~\cite{Zhang:2021:NeRFactor,Liang:2024:GSIR,Gao:2024:R3DG,Sabae:2026:AEGIR,Liang:2026:LuxRemix}, but they remain fields or sets of Gaussians, not the meshes that renderers and simulators use. Inverse rendering of indoor scenes recovers the materials and emitters of a room~\cite{Azinovic:2019:IPT,NimierDavid:2021:Material,Wu:2023:FIPT,Lin:2025:IRIS} but takes its geometry as given and fixed. Generative models conditioned on the photos predict meshes, per object~\cite{Chen:2026:SAM3D,Xiang:2025:TRELLIS,Xiang:2025:TRELLIS2} or for a whole scene~\cite{Schmid:2026:GenRecon}, and real-to-sim pipelines assemble generated or retrieved assets into a full scene~\cite{Dai:2024:ACDC,Ranawaka:2026:SimFoundry}. Their meshes are editable, but their shape and appearance are generated, not optimized to match the photos.

\paragraph{Differentiable rendering.} Differentiable path tracing~\cite{Li:2018:DMC,Zhang:2020:PSDR} gives the gradient of a rendered image with respect to geometry, materials, lights, and cameras. Gradient-based optimization has been used to fit the parameters of procedural material graphs~\cite{Shi:2020:MATch,Hu:2022:Proxies,Li:2023:DiffMatV2} and shape programs~\cite{Yuan:2024:DiffCSG,Stekovic:2025:PyTorchGeoNodes}, and to refine an object from a neural reconstruction~\cite{Sun:2023:NeuralPBIR}. In all of these, the discrete structure (mesh topology or a hand-written program) is fixed beforehand, and gradients change only its parameters. \ours{} alternates between revising the discrete structure and fitting the continuous parameters, so a structure that the photos contradict is corrected rather than kept.

\paragraph{Vision-language agents for 3D.}
VLM agents can build a scene by writing code for a content-creation tool and revising it after looking at the rendered images~\cite{Hu:2024:SceneCraft,Huang:2024:BlenderAlchemy,Ahuja:2025:BlenderMCP,Gu:2025:BlenderGym}, and agentic reconstruction pipelines apply this loop to a single image~\cite{Yin:2026:VIGA,He:2026:ThinkingInBlender,Kim:2026:SceneConductor,Sun:2026:HARMONY,Luo:2026:SceneRig,Li:2026:LEGOAnything} or to videos or scans~\cite{Qin:2026:Lucida,Lin:2026:GRASE,Xie:2026:CoDimRecon,Huang:2026:LiteRealityAgent,Mazur:2026:AgentSTAR}.
VLMs set continuous parameters by code edits based on derivative-free search, but they struggle with precise spatial control~\cite{Liu:2025:IR3DBench}. 
\ours{} also uses VLM agents but does not rely on them to set continuous parameters: its agents call fitting tools instead of editing parameter values through the API of content-creation tools.

\paragraph{Agents with gradient-based optimization.}
A few agentic pipelines fit geometry with gradients.
GATOR~\cite{Wu:2026:GATOR}, Fysiverse~\cite{Wang:2026:Fysiverse}, and AGILE~\cite{Shi:2026:AGILE} refine the pose and scale of an already reconstructed object against object masks or depth, in a fixed stage outside the agent loop.
The concurrent NeoWorld-3~\cite{Soong:2026:NeoWorld3} is closest to our work: it calls the fit from within the agent's build-and-revise loop and applies it to shape, with agents writing geometry programs and revising their structure while gradient-based optimization fits the programs' parameters to silhouette, contour, and depth terms through a differentiable rasterizer~\cite{Laine:2020:Nvdiffrast}.
\ours{} extends this agentic workflow to the whole scene program, not only to geometry.
Shapes, materials, light groups, and the camera response are fit through a differentiable path tracer, so shadows and inter-reflections are attributed to lights and geometry rather than baked into albedo.

\section{System Overview}
\label{sec:overview}

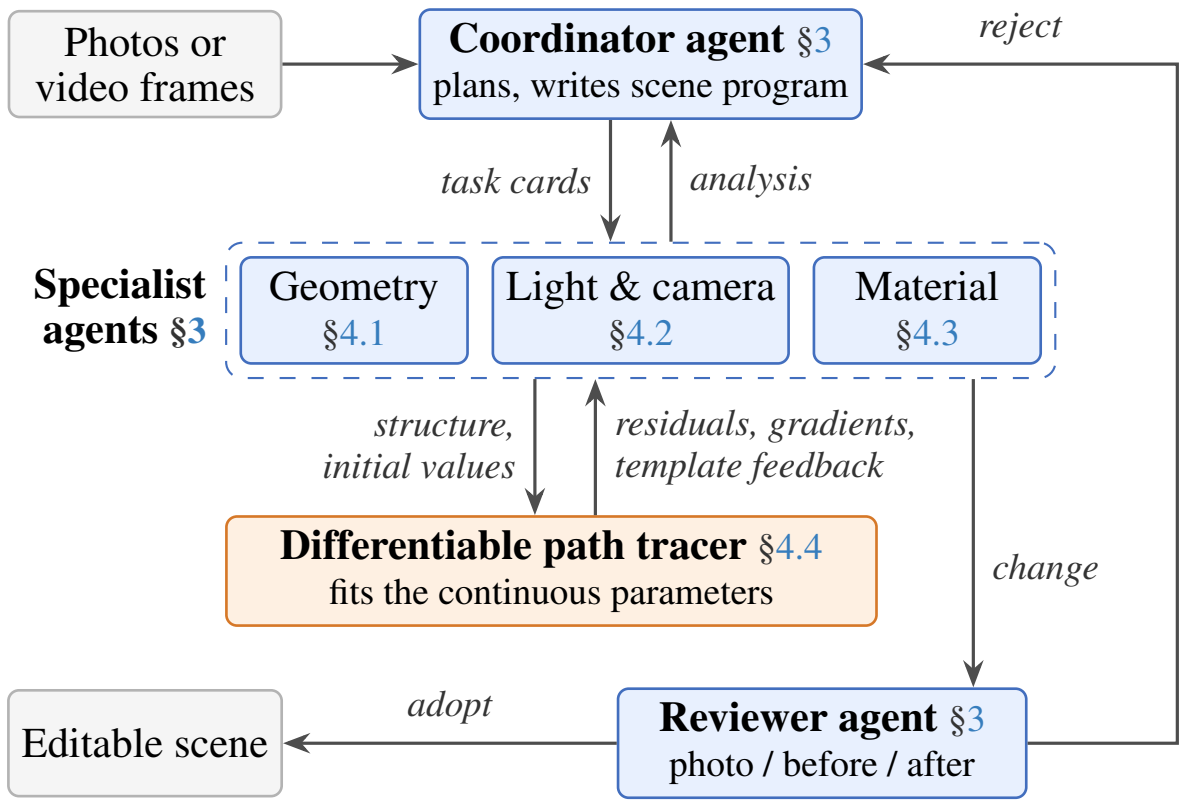
\begin{figure}[t]
\centering
\begin{tikzpicture}[
    font=\footnotesize,
    >={Stealth[length=1.8mm]},
    box/.style={draw, rounded corners=2pt, align=center, minimum height=7mm, inner sep=2.5pt, line width=0.5pt},
    agent/.style={box, fill=agentfill, draw=agentdraw},
    render/.style={box, fill=renderfill, draw=renderdraw},
    io/.style={box, fill=gray!8, draw=gray!60},
    flow/.style={->, line width=0.6pt, draw=gray!60!black},
    lab/.style={font=\scriptsize\itshape, text=gray!40!black, align=right},
  ]
  \node[agent, minimum width=27mm] (coord) at (0,0) {\textbf{Coordinator agent} {\scriptsize\color{gray!40!black}\S\ref{sec:overview}}\\[-1pt]{\scriptsize plans, writes scene program}};
  \node[agent, below=9mm of coord, minimum width=15mm] (light) {Light \& camera\\[-1pt]{\scriptsize\color{gray!40!black}\S\ref{sec:light}}};
  \node[agent, left=1.5mm of light, minimum width=15mm, minimum height=7mm] (geo) {Geometry\\[-1pt]{\scriptsize\color{gray!40!black}\S\ref{sec:geometry}}};
  \node[agent, right=1.5mm of light, minimum width=15mm, minimum height=7mm] (mat) {Material\\[-1pt]{\scriptsize\color{gray!40!black}\S\ref{sec:material}}};
  \begin{scope}[on background layer]
    \node[draw=agentdraw, dashed, rounded corners=3pt, fit=(geo)(light)(mat), inner sep=2.5pt] (spec) {};
  \end{scope}
  \node[font=\footnotesize\bfseries, anchor=east, align=right] at (spec.west) {Specialist\\[-1pt]agents {\scriptsize\color{gray!40!black}\S\ref{sec:overview}}};
  \node[render, anchor=north west, minimum width=43mm] (dr) at ([yshift=-9mm]spec.south west)
       {\textbf{Differentiable path tracer} {\scriptsize\color{gray!40!black}\S\ref{sec:gradopt}}\\[-1pt]{\scriptsize fits the continuous parameters}};
  \path (1.2,0 |- dr.south) coordinate (revtop);
  \node[agent, below=4mm of revtop, minimum width=27mm] (rev) {\textbf{Reviewer agent} {\scriptsize\color{gray!40!black}\S\ref{sec:overview}}\\[-1pt]{\scriptsize photo / before / after}};

  \node[io, left=9mm of coord, minimum width=18mm] (in) {Photos or\\[-1pt]video frames};
  \node[io, minimum width=18mm] (out) at (in |- rev) {Editable scene};

  \draw[flow] (in) -- (coord);
  \draw[flow] (-0.2,0 |- coord.south) -- node[lab, left] {task cards} (-0.2,0 |- spec.north);
  \draw[flow] (0.2,0 |- spec.north) -- node[lab, right, align=left] {analysis} (0.2,0 |- coord.south);
  \draw[flow] (-0.7,0 |- spec.south) -- node[lab, left] {structure,\\initial values} (-0.7,0 |- dr.north);
  \draw[flow] (-0.3,0 |- dr.north) -- node[lab, right, align=left] {residuals, gradients,\\template feedback} (-0.3,0 |- spec.south);
  \draw[flow] (2.2,0 |- spec.south) -- node[lab, right, align=left, pos=0.62] {change} (2.2,0 |- rev.north);
  \draw[flow] (rev) -- node[lab, above, align=center] {adopt} (out);
  \coordinate (lx) at ([xshift=8mm]spec.east);
  \draw[flow] (rev.east) -- (rev.east -| lx) |- node[lab, above, pos=0.75, align=center] {reject} (coord.east);
\end{tikzpicture}
\caption{Overview of \ours{}. Three types of agents (blue) work with a differentiable path tracer (orange); section numbers point to their descriptions. The coordinator agent splits the work into task cards, one per scene element. Each specialist agent handles one task card: it uses the differentiable path tracer to fit its element's parameters and decides from the returned information whether to keep optimizing or to revise the structure. The reviewer agent either adopts a change into the scene program or rejects it.}
\label{fig:overview}
\end{figure}

\ours{} takes photos or video frames of a scene and produces a \emph{scene program}: objects with their shape and shader programs, groups of lights, and a camera model.
Its \emph{structure} is discrete: which objects, lights, and materials exist, and how each one is represented.
Its \emph{parameters} are continuous values that the structure exposes, such as object poses, shader-program values, light powers, and the camera response.
Agents write and revise the structure, and for a given structure a differentiable path tracer fits the parameters to the photos.
Three types of agents work together (\cref{fig:overview}): a coordinator that plans, specialists that each fit one element, and a reviewer that judges their results.

\paragraph{Coordinator agent.}
The coordinator plans the reconstruction and orchestrates the other agents.
It first infers what the photos show: objects and their parts, architectural structure, fixtures, materials, and light sources.
From this inventory, it writes the first scene program and splits the work into \emph{task cards}.
A card covers one scene element (an object, a light group, a material, or the camera) and identifies its fit views (the input photos that the element is fitted to), what may be changed, a step budget, and the criteria for acceptance.
The coordinator dispatches each card to a specialist agent.

\paragraph{Specialist agents.}
A specialist is a short-lived agent for one task card.
It sets its element's structure and initial values and then calls the differentiable path tracer to fit the continuous parameters.
A fit returns the fitted values with three types of information:
(1) per-view residual maps, the per-pixel differences between the renders and the photos, which show where the fit still falls short,
(2) gradients of the image loss with respect to the element's parameters,
and (3) \emph{template feedback} listing signs that the structure itself is wrong: parameters stuck at their bounds, such as a pot's handles that the fit squeezes into thin bars (\cref{fig:shapefit}), and residual regions that no parameter value can remove, such as a ceiling bulkhead missing from a room shell. %
The specialist reads this information and either keeps optimizing or revises the structure of its element (e.g., how an object is represented or which material model to use). 
Each type of specialist follows a user-specified guide, which maps common problems to tools (e.g., when to fit a shape program and when to search instead of following a gradient).
For changes beyond one element (e.g., how lights are grouped), it returns its analysis to the coordinator, which issues new task cards.

\paragraph{Reviewer agent.}
A reviewer judges the change from a task card before it enters the scene program.
The reviewer compares crops of the photos with rendered images before and after the change, on the card's fit views and on unseen validation views.
It adopts a change that matches the photos more closely than the current scene program; otherwise it rejects the change and sends the task card back to the coordinator with what to revise.

\section{Optimizing Scene Elements}
\label{sec:components}

Differentiable rendering complements agents best in setting precise continuous values. However, it needs a scene whose parameters are differentiable. To make it useful in our agentic pipeline, we define scene elements whose structure an agent can write and whose continuous parameters are differentiable. Each subsection (\cref{sec:geometry}--\ref{sec:material}) corresponds to one type of specialist described in \cref{sec:overview}: we show the representation that the specialist writes, the fitting process it calls, and the feedback that tells it to revise the structure. \Cref{sec:gradopt} describes the differentiable renderer behind these fits and the interface through which agents call it.

\subsection{Geometry}
\label{sec:geometry}

\paragraph{Representation.} Each object is a shape program that generates its complete mesh. A shape program is equivalent to a Blender Geometry Nodes tree, and the two convert into each other. The geometry specialist writes the tree directly, and its inputs, such as part dimensions and spacings, are the program's parameters. The same tree therefore stays editable in Blender, while our differentiable renderer makes every vertex a differentiable function of its parameters. A program's parameters span a family of shapes with the same structure: for a table, the top size, leg length, and leg placement, but not the number of legs, which is a structural change made by the specialist. Shape programs are the default representation. Only for an object it cannot model as a program, the geometry specialist requests a candidate mesh from a generative model such as SAM~3D~\cite{Chen:2026:SAM3D}; such meshes make up a small fraction of the objects in our scenes.

\begin{figure}[t]
\centering
\newlength{\sfu}\setlength{\sfu}{\dimexpr\linewidth/1509\relax}%
\definecolor{sfred}{RGB}{176,26,46}%
\definecolor{sfblue}{RGB}{31,98,170}%
\begin{tikzpicture}[x=\sfu, y=\sfu, >=latex, every node/.style={inner sep=0}]
  \foreach \x/\w in {0/320, 334/382, 730/382, 1126/382}
    \draw[draw=gray!35, fill=gray!8, rounded corners=5pt, line width=0.6pt] (\x,0) rectangle (\x+\w,690);
  \node[font=\small] at (160, 650) {Input photo};
  \node[font=\small] at (525, 650) {v1 (coarse)};
  \node[font=\small] at (921, 650) {v2};
  \node[font=\small] at (1317, 650) {v3};
  \node at (160, 330) {\includegraphics[width=250\sfu]{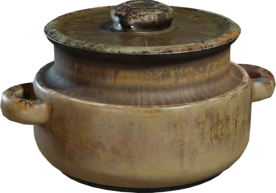}};
  \node at (525, 500) {\includegraphics[width=360\sfu]{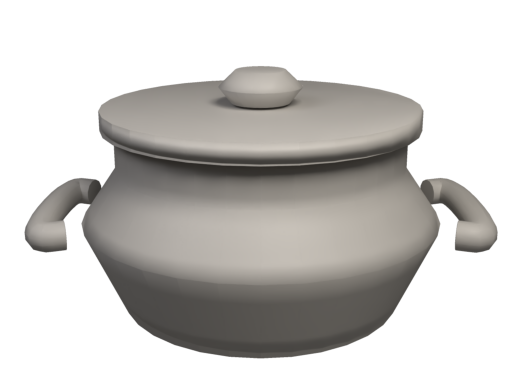}};
  \node at (525, 165) {\includegraphics[width=360\sfu]{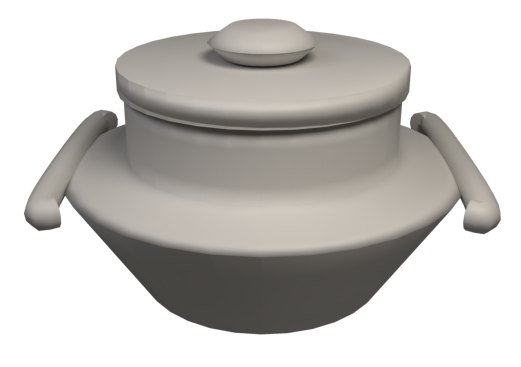}};
  \node at (921, 500) {\includegraphics[width=360\sfu]{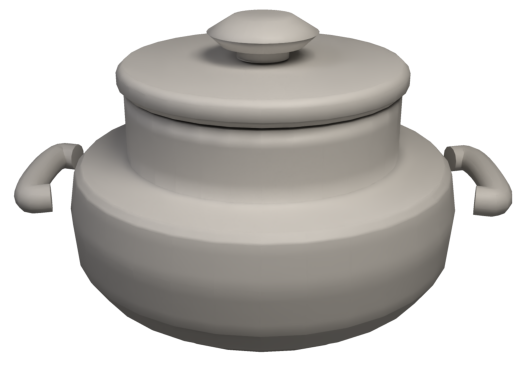}};
  \node at (921, 165) {\includegraphics[width=360\sfu]{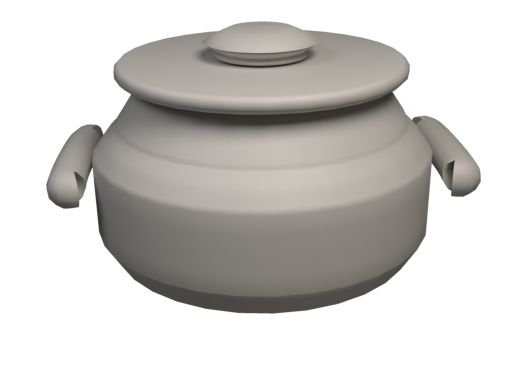}};
  \node at (1317, 500) {\includegraphics[width=360\sfu]{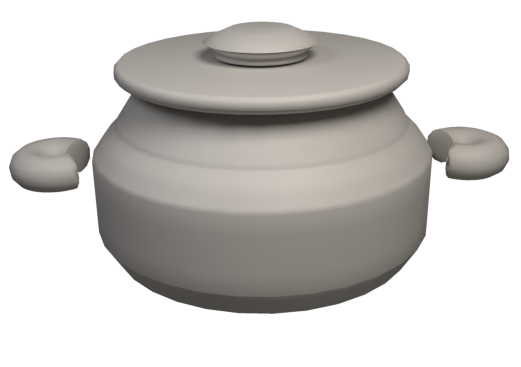}};
  \node at (1317, 165) {\includegraphics[width=360\sfu]{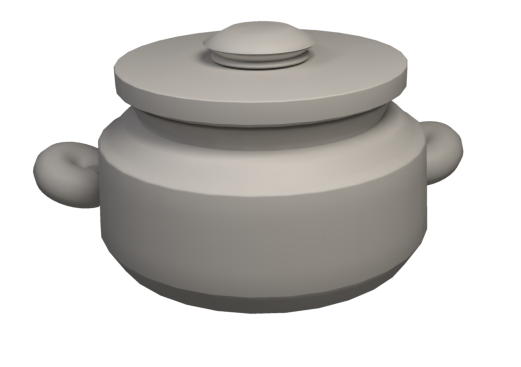}};
  \foreach \x in {437, 833, 1229} {
    \draw[->, sfblue, line width=1.1pt] (\x, 355) -- (\x, 285);
    \node[anchor=west, font=\scriptsize, text=sfblue] at (\x+18, 320) {diff. optimize};
  }
  \draw[->, sfred, line width=1.3pt] (215, 697) to[bend left=22] (480, 697);
  \draw[->, sfred, line width=1.3pt] (570, 697) to[bend left=22] (890, 697);
  \draw[->, sfred, line width=1.3pt] (966, 697) to[bend left=22] (1290, 697);
  \node[font=\footnotesize\bfseries, text=sfred] at (347, 814) {initialize};
  \node[font=\scriptsize\itshape, text=gray!70!black] at (347, 762) {from photo};
  \node[font=\footnotesize\bfseries, text=sfred] at (730, 814) {agent revises};
  \node[font=\scriptsize\itshape, text=gray!70!black] at (730, 762) {profile, knob};
  \node[font=\footnotesize\bfseries, text=sfred] at (1128, 814) {agent revises};
  \node[font=\scriptsize\itshape, text=gray!70!black] at (1128, 762) {ring handles};
\end{tikzpicture}
\caption{Refining a shape program of a pot from one photo (top: as written; bottom: fitted). v1 is coarse; v2 adds a foot, shoulder, and neck to the body and a stem to the knob; v3 replaces the handles, which the fit squeezes into thin bars, with open rings.}
\label{fig:shapefit}
\end{figure}

\paragraph{Fitting and revision.} Shape programs are fitted with a screen-space edge term (\cref{sec:gradopt}) to multi-view part masks and monocular normals from MoGe-2~\cite{Wang:2025:MoGe2}. Generated meshes receive a pose fit and then vertex refinement using the differentiable path tracer. When the residuals or template feedback point to a structural error, such as handles that the fit squeezes into thin bars, the geometry specialist edits the program and fits it again (demonstrated in \cref{fig:shapefit}).

\subsection{Light and Camera}
\label{sec:light}

\paragraph{Representation.} A light is an emitter object in the scene program: a sun, a sky (environment lobes or an environment image), an area, point, or spot light, or an emissive mesh. Lights that share parameters are grouped (one lamp type, a room's ceiling fixtures), so each group has a few differentiable scalars: strength, color temperature, shade transmission, and pose. Starting from the coordinator's inventory, the light specialist separates emitters from bright surfaces and decides whether a sun is present; a light that no photo shows directly is inferred from its effects, such as a pool of light or the direction of a shadow. Capture frames are registered with VGGT~\cite{Wang:2025:VGGT}, scaled to metric with MoGe-2~\cite{Wang:2025:MoGe2} depth, and rotated so that the coordinate axes follow the room's main wall directions and the vertical. Each frame is a perspective camera followed by a differentiable camera response (exposure, white balance, and tone curve) applied in display space.

\paragraph{Fitting and revision.} Light groups, the sun, the environment, and the camera response are fitted with the materials fixed (\cref{sec:material}). Gradients reach a light through the surfaces it illuminates, so the power of a light that no photo shows directly is set in the same way. Residual regions that no light power can explain, such as a pool of light without a source in the scene program, lead the light specialist to add an emitter or change a light's model; regrouping lights goes back to the coordinator (\cref{sec:overview}).

\subsection{Material}
\label{sec:material}

\paragraph{Representation.} Surfaces use one of two physically based models (\cref{tab:materials}). \textbf{OpenPBR}~\cite{ASWF:2026:OpenPBR}, an open uber-shader standard, layers a diffuse or metallic base, specular, coat, fuzz, thin film, transmission, and subsurface scattering, and covers the solid materials of a room. \textbf{SpongeCake}~\cite{Wang:2022:SpongeCake} represents cloth as layers of a volumetric microflake medium, including thin fabrics that transmit light, such as curtains. Spatially varying appearance comes from shader programs. Like shape programs, a shader program converts to and from a Blender shader node graph, and our differentiable executor evaluates it at each surface point. One program drives all spatially varying inputs of a material, so the fitted texture stays within the patterns that the program can produce instead of drifting texel by texel, and grout lines, wood pores, or worn edges stay consistent across channels. The graph's exposed values and colors are its parameters, and texel gradients reach them through every float operation. A program's parameters span the variations of one pattern, such as plank width, grain contrast, and colors for a wood floor; a different pattern needs a different program. For a shader program, the material specialist retrieves a candidate from a procedural material library~\cite{Anonymous:2026:MatDuet} by color-independent CLIP~\cite{Radford:2021:CLIP} image search, as in procedural material capture~\cite{Shi:2020:MATch,Yan:2023:PSDRRoom}.

\begin{figure}[t]
\centering
\begin{tikzpicture}[
    font=\scriptsize,
    >={Stealth[length=1.5mm]},
    img/.style={inner sep=0, anchor=north west},
    tag/.style={anchor=north west, fill=white, fill opacity=0.8, text opacity=1, font=\tiny, inner sep=1pt, rounded corners=1pt},
    flow/.style={->, line width=0.6pt, draw=gray!50!black},
    psnr/.style={anchor=south east, fill=black, fill opacity=0.6, text opacity=1, text=white, font=\tiny\sffamily, inner sep=1pt, rounded corners=1pt},
  ]
  \pgfmathsetlengthmacro\S{0.326\columnwidth}  %
  \def\G{0.011\columnwidth}  %
  \def\V{0.045\columnwidth}  %
  \coordinate (c1) at (0,0);
  \coordinate (c2) at ($(c1)+(\S+\G,0)$);
  \coordinate (c3) at ($(c2)+(\S+\G,0)$);
  \node[img] (crop)  at (c1) {\includegraphics[width=\S]{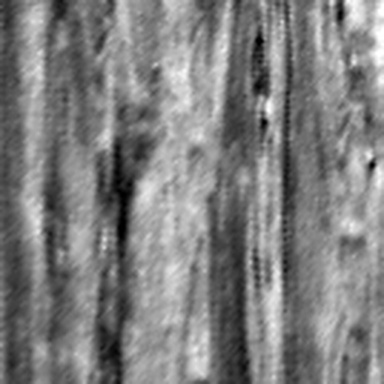}};
  \node[img] (query) at (c2) {\includegraphics[width=\S]{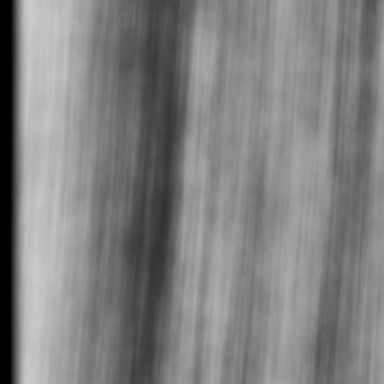}};
  \node[img] (s1tex) at (c3) {\includegraphics[width=\S]{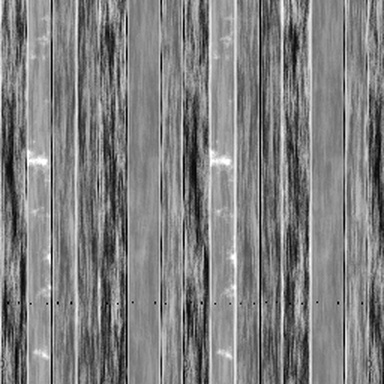}};
  \coordinate (r) at (0,-\S-\V);
  \node[img] (target) at ($(c1)+(r)$) {\includegraphics[width=\S]{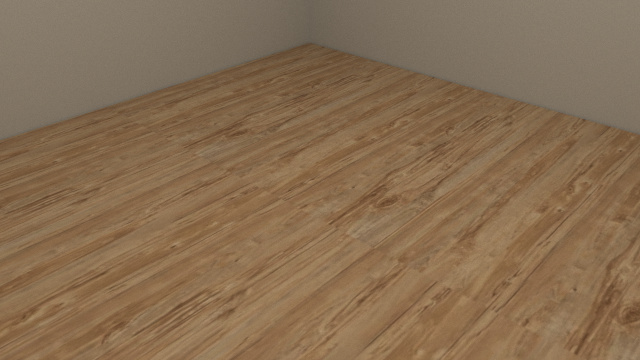}};
  \node[img] (s2)     at ($(c2)+(r)$) {\includegraphics[width=\S]{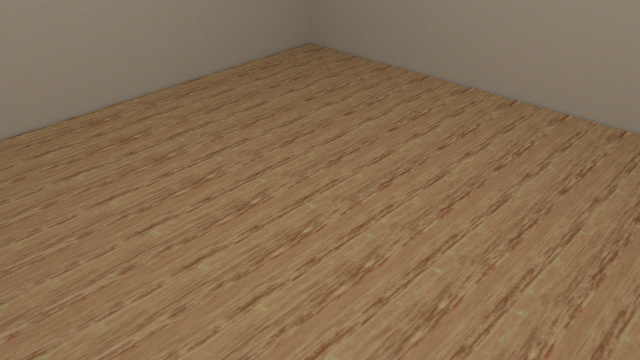}};
  \node[img] (s1)     at ($(c3)+(r)$) {\includegraphics[width=\S]{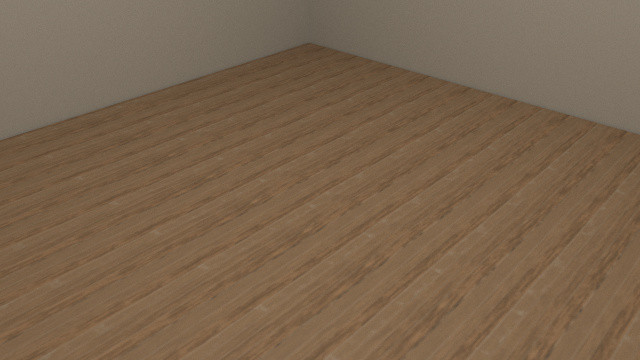}};
  \node[tag] at ([shift={(1pt,-1pt)}]crop.north west)   {(b) Target patch};
  \node[tag] at ([shift={(1pt,-1pt)}]query.north west)  {(c) CLIP search result};
  \node[tag] at ([shift={(1pt,-1pt)}]s1tex.north west)  {(d) Stage-1 texture};
  \node[tag] at ([shift={(1pt,-1pt)}]target.north west) {(a) Target};
  \node[tag] at ([shift={(1pt,-1pt)}]s2.north west)     {(f) Stage 2, rendered};
  \node[tag] at ([shift={(1pt,-1pt)}]s1.north west)     {(e) Stage 1, rendered};
  \node[psnr] at ([shift={(-1pt,1pt)}]s1.south east)    {25.82\,dB};
  \node[psnr] at ([shift={(-1pt,1pt)}]s2.south east)    {\textbf{28.29}\,dB};
  \node[psnr] at ([shift={(-1pt,1pt)}]query.south east) {Gram 8.77};
  \node[psnr] at ([shift={(-1pt,1pt)}]s1tex.south east) {Gram \textbf{2.32}};
  \draw[flow] ([xshift={0.2*\S}]crop.north)  to[bend left=28] ([xshift={-0.2*\S}]query.north);
  \draw[flow] ([xshift={0.2*\S}]query.north) to[bend left=28] ([xshift={-0.2*\S}]s1tex.north);
  \draw[flow] ([xshift={-0.2*\S}]s1.south)   to[bend left=28] ([xshift={0.2*\S}]s2.south);
  \draw[flow] (target.north) -- (crop.south);
  \draw[flow] (s1tex.south) -- (s1.north);
\end{tikzpicture}
\caption{Fitting a shader program to a wood floor (a) that no library program reproduces exactly. Stage~1 fits the retrieved program (c) to the texture statistics of the rectified patch (b), producing (d) and (e). Stage~2 refines its colors through the differentiable renderer (f). Corners: Gram loss to (b) or PSNR against (a).}
\label{fig:wood}
\end{figure}

\paragraph{Fitting and revision.} Because a brighter light and a brighter albedo explain a photo equally well, lights and materials are fitted in alternating passes: the lights with the materials fixed (\cref{sec:light}), then material parameters jointly across views with the lights fixed. A shader program is fitted in two stages (\cref{fig:wood}). Its pattern parameters are fitted to the photo's texture statistics on a rectified patch, independently of lighting, by optimizing a VGG Gram-matrix loss~\cite{Gatys:2015:Texture}, similar to previous procedural material capture~\cite{Shi:2020:MATch,Yeh:2022:PhotoScene,Yan:2023:PSDRRoom,Anonymous:2026:MatDuet}; its colors are then refined through the renderer. When residuals remain that no parameter value removes, such as a pattern the retrieved program cannot produce, the material specialist modifies the program or switches the material model and fits again.

\begin{table}[t]
\centering
\footnotesize
\definecolor{tabprog}{RGB}{52,104,150}%
\definecolor{tabtex}{RGB}{168,98,54}%
\newcommand{\tprog}[1]{\textcolor{tabprog}{#1}}%
\newcommand{\ttex}[1]{\textcolor{tabtex}{#1}}%
\setlength{\tabcolsep}{3pt}
\begin{tabular}{@{}lp{0.74\columnwidth}@{}}
\toprule
Lobe / layer & Parameters \\
\midrule
\multicolumn{2}{@{}l}{\textbf{OpenPBR}} \\
Base & weight, \tprog{color}, \tprog{metalness}, \tprog{diffuse roughness} \\
Specular & \tprog{weight}, \tprog{tint}, \tprog{roughness}, \tprog{anisotropy}, \tprog{IOR} \\
Coat & \tprog{weight}, \tprog{tint}, \tprog{roughness}, anisotropy, \tprog{IOR}, darkening \\
Fuzz (sheen) & \tprog{weight}, \tprog{color}, \tprog{roughness} \\
Transmission & \tprog{weight}, color, depth, scatter, dispersion \\
Subsurface & \tprog{weight}, color, radius, scatter anisotropy \\
Thin film & weight, \tprog{thickness}, \tprog{IOR} \\
Emission & \tprog{color}, \tprog{luminance} \\
Geometry & \tprog{normal map / bump height} \\
\midrule
\multicolumn{2}{@{}l}{\textbf{SpongeCake}} \\
Body layer & \ttex{albedo}, optical thickness, SGGX roughness, fiber / HG phase \\
Top layer & \ttex{albedo}, optical thickness, roughness \\
Base & \ttex{color}, weight; forward multiple-scattering lobes \\
Geometry & \ttex{normal map} \\
\bottomrule
\end{tabular}
\caption{Material parameters; all are differentiable. \tprog{Blue}: driven by a shader program (\cref{sec:material}); \ttex{orange}: texture-mapped; black: uniform over the material. %
}
\label{tab:materials}
\end{table}

\subsection{Implementation}
\label{sec:gradopt}

\paragraph{Differentiable rendering.} All fits in \cref{sec:geometry,sec:light,sec:material} run through one differentiable renderer, which the specialists call as tools through the Model Context Protocol (MCP). Images are rendered by a path tracer built on Falcor2~\cite{NVIDIA:2026:Falcor2}, to which we added differentiable rendering based on PSDR~\cite{Zhang:2020:PSDR,Xu:2026:Robust}. Its gradients are unbiased and account for every effect of a change in geometry or material on the image, including shadows, reflections, and visibility changes. Geometry fits that need no shading use a variant of PSDR's primary-edge term in screen space: it renders masks and normals of flat-colored triangles and integrates over the visible edges in each pixel analytically, which gives exact, noise-free gradients at a small fraction of the cost. Vertex gradients reach shape-program parameters through the program's Jacobian, and texel gradients reach shader-program parameters through the node graph.

\paragraph{Agent interface.} The renderer is exposed to the agents through an MCP server as rendering, fitting, and review tools that operate on the scene program. Unlike Blender-MCP~\cite{Ahuja:2025:BlenderMCP}, whose tools expose Blender's editing API, our tools expose fits; Blender serves only as an authoring format for shape and shader programs. A fit call names the parameters to optimize (by key pattern, with optional bounds and fixed keys), the image crops to fit to, the loss, and a budget (iterations, samples per pixel, step size); through these arguments the agents choose the settings of each fit. Each call runs as a job on a GPU queue and returns its result as a patch that enters the scene program only through the reviewer. Everything below the scene program stays hidden: the agents never see or write gradient code, path- and boundary-sampling estimators, shader compilation, or how program parameters are baked into meshes and textures.

\section{Experiments}
\label{sec:experiments}

\subsection{Setup}
\paragraph{Scenes.} We evaluate our method on six scenes from three datasets (\cref{tab:scenes}). Three of them are hand-held video tours of different houses from RoomTour3D~\cite{Han:2025:RoomTour3D}, two are DSLR captures from the Eyeful Tower dataset~\cite{Xu:2023:VRNeRF}, and the last one is an office from ScanNet++~\cite{Yeshwanth:2023:ScanNetpp}.
In each scene, some frames are held out: the agents never see them, and they are used only for evaluation. 

\begin{table}[t]
\centering
\caption{Scenes. Fit / held-out: frames our reconstruction is fitted to and frames it never sees.}
\label{tab:scenes}
\setlength{\tabcolsep}{3pt}
\resizebox{\columnwidth}{!}{%
\begin{tabular}{@{}llccl@{}}
\toprule
Scene & Capture & Fit & Held-out & Used in \\
\midrule
House tour A: bedroom, bath, closet & phone video & 34 & 3 & \cref{fig:comparison} \\
House tour B: kitchen, dining, living & phone video & 31 & 3 & \cref{fig:comparison} \\
House tour C: bedroom with translucent curtains & phone video & 13 & 3 & \cref{fig:gi,fig:curtain} \\
Eyeful Tower kitchen & DSLR & 24 & 3 & \cref{fig:texzoom,fig:nodiff,fig:gi,fig:materials} \\
Eyeful Tower apartment & DSLR & 10 & 2 & \cref{fig:teaser,fig:materials} \\
ScanNet++ office (c50d2d1d42) & DSLR & 308 & 19 & \cref{tab:scannetpp}, \cref{fig:comparison} \\
\bottomrule
\end{tabular}}
\end{table}

\paragraph{Cameras.} On scenes captured by DSLR cameras, we use the dataset's original camera poses and intrinsics; ScanNet++ images are undistorted and used at $876\times584$ resolution. When camera poses are unavailable, the agent uses VGGT~\cite{Wang:2025:VGGT} to register the cameras.

\paragraph{Agent.} Every agent of \ours{} (coordinator, specialists, and reviewer) runs Claude Opus~5.5 (Fable~5.2 for the apartment),\footnote{We also tried GPT-6 Astra as the agent model; its reconstructions were worse than those using Claude Opus~5.5.} and so does the agent of the Blender-MCP baseline. We will release our code and data.

\subsection{Comparisons}

We compare \textbf{\ours{}} with \textbf{GS-IR}~\cite{Liang:2024:GSIR}, which uses a relightable Gaussian representation; \textbf{GenRecon}~\cite{Schmid:2026:GenRecon}, which generates textured PBR meshes from photos; and \textbf{Blender-MCP}~\cite{Ahuja:2025:BlenderMCP}, in which the same vision-language agent builds the scene in Blender through the Blender MCP server and fits it by inspecting rendered images from Blender's Cycles renderer, without differentiable rendering. Other baseline candidates either do not release code~\cite{Sabae:2026:AEGIR,Liang:2026:LuxRemix,Xie:2026:CoDimRecon,Wu:2026:GATOR} or assume that the scene geometry is known~\cite{Wu:2023:FIPT,Lin:2025:IRIS}. Most agentic reconstruction methods~\cite{Hu:2024:SceneCraft,Huang:2024:BlenderAlchemy,Yin:2026:VIGA,Huang:2026:LiteRealityAgent} run the same render-and-edit loop in Blender as the Blender-MCP baseline, though some expose only a restricted set of tools~\cite{Yin:2026:VIGA}. Our implementation of Blender-MCP uses the same model as \ours{} and the full Blender API, so we expect it to perform on par with or better than the existing agentic reconstruction methods: all of them set continuous parameters by judging rendered images~\cite{Liu:2025:IR3DBench,Li:2026:LEGOAnything}. All baselines use the default settings of their released code.

\begin{figure*}[t]
\centering
\setlength{\tabcolsep}{1pt}%
\renewcommand{\arraystretch}{0.6}%
\setlength{\cmpw}{0.196\textwidth}%
\newcommand{\psnrimg}[2]{\begin{tikzpicture}
  \node[inner sep=0, anchor=south west] (im) at (0,0) {\includegraphics[width=\cmpw]{#1}};
  \node[anchor=south east, fill=black, fill opacity=0.6, text opacity=1, text=white,
        font=\scriptsize\sffamily, inner sep=1.5pt, rounded corners=1pt] at ([shift={(-1.5pt,1.5pt)}]im.south east) {#2};
\end{tikzpicture}}%
\newcommand{\cmprow}[5]{%
  \includegraphics[width=\cmpw]{fig/comparison/cmp_#1_ref.jpg} &
  \psnrimg{fig/comparison/cmp_#1_ours.jpg}{#5} &
  \psnrimg{fig/comparison/cmp_#1_bmcp.jpg}{#4} &
  \psnrimg{fig/comparison/cmp_#1_genrecon.jpg}{#3} &
  \psnrimg{fig/comparison/cmp_#1_gsir.jpg}{#2} \\}
\begin{tabular}{@{}ccccc@{}}
\small Photo (held-out) & \small \ours{} & \small Blender-MCP & \small GenRecon & \small GS-IR \\[2pt]
\cmprow{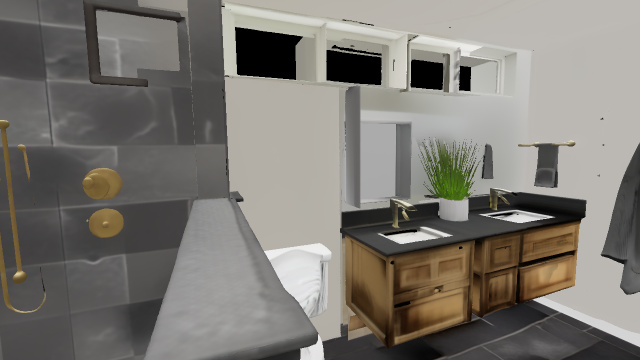}{0.408}{0.471}{0.453}{\textbf{0.407}}
\cmprow{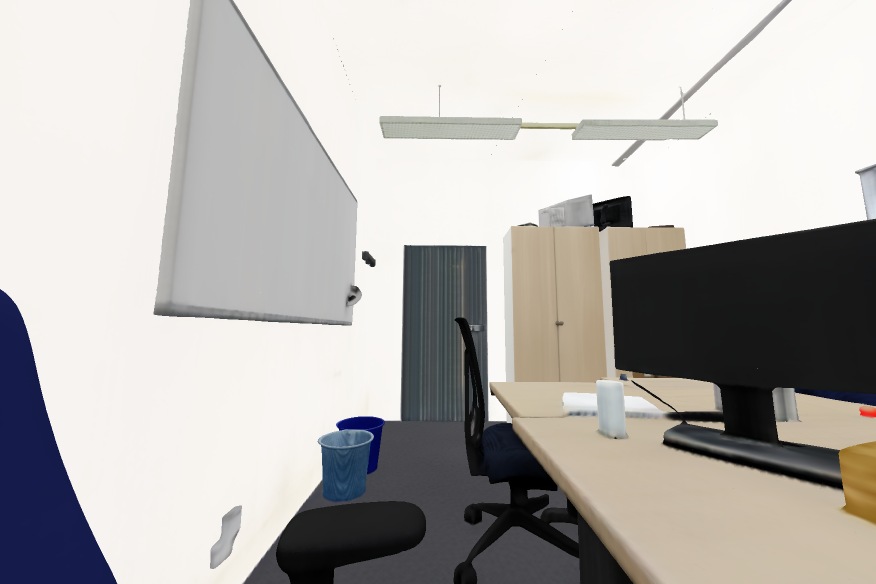}{0.257}{0.427}{0.346}{\textbf{0.235}}
\cmprow{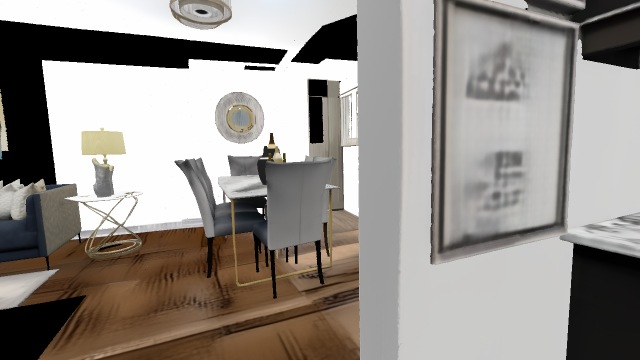}{0.455}{0.521}{0.541}{\textbf{0.329}}
\end{tabular}
\caption{Held-out views of house tour A (top), the ScanNet++ office (middle), and house tour B (bottom), with LPIPS (lower is better) in each corner.}
\label{fig:comparison}
\end{figure*}

\Cref{fig:comparison} and \cref{tab:scannetpp} compare the reconstructions on held-out views: \ours{} matches closest to the photos and has the lowest Chamfer distance to the ScanNet++ laser scan. GS-IR models direct light as a single distant environment map, so it cannot represent the lamps and windows of a room. Moreover, it breaks up into floaters when the camera is away from the training views. GenRecon produces geometrically accurate meshes but does not estimate lighting. Its renderings, shown as unlit base color, therefore differ substantially from the photos. Blender-MCP, which uses the same agents as \ours{} but without differentiable rendering, shows errors in camera framing and room layout, and its hand-set materials miss texture details such as the writing on the office whiteboard.

\begin{table}[t]
\centering
\caption{ScanNet++ office (scene c50d2d1d42). Left: image metrics from the 19 held-out DSLR views at $876\times584$ resolution, without color or exposure correction. Right: geometric metrics against the laser scan, following the protocol of GenRecon~\cite{Schmid:2026:GenRecon} (Chamfer distance, F-score at 10\,cm, normal consistency). Best and second best are shaded red and orange.}
\label{tab:scannetpp}
\setlength{\tabcolsep}{3pt}
\resizebox{\columnwidth}{!}{%
\begin{tabular}{@{}lcccccc@{}}
\toprule
& \multicolumn{3}{c}{Held-out views} & \multicolumn{3}{c}{Geometry} \\
\cmidrule(lr){2-4}\cmidrule(lr){5-7}
Method & PSNR$\uparrow$ & SSIM$\uparrow$ & LPIPS$\downarrow$ & CD (cm)$\downarrow$ & F@10cm$\uparrow$ & NC$\uparrow$ \\
\midrule
GenRecon~\cite{Schmid:2026:GenRecon} & 12.45 & 0.735 & 0.454 & \second{4.61} & \best{0.889} & \best{0.849} \\
Blender-MCP~\cite{Ahuja:2025:BlenderMCP} & \second{16.84} & \second{0.770} & \second{0.385} & 6.80 & 0.809 & 0.794 \\
\ours{} & \best{18.98} & \best{0.803} & \best{0.260} & \best{4.18} & \second{0.863} & \second{0.842} \\
\bottomrule
\end{tabular}}
\end{table}

\subsection{Material Fidelity}

Held-out PSNR averages over whole images and reveals little about whether individual materials are accurate, so we inspect the material close-ups directly and compare them with the reference photos.

\begin{figure}[t]
\centering
\includegraphics[width=\columnwidth]{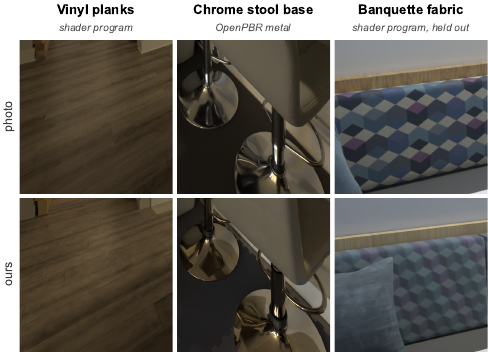}
\caption{Material close-ups. Top: photos; bottom: our scenes rendered from the same cameras. Headings name the material and the part of the scene program that produces it.}
\label{fig:materials}
\end{figure}

\paragraph{Material detail.} Close-ups rendered from our reconstructions (\cref{fig:materials}) show that the material models and shader programs reproduce accurate, spatially varying appearance. %

\begin{figure}[t]
\centering
\setlength{\tabcolsep}{1pt}%
\renewcommand{\arraystretch}{0.6}%
\setlength{\cmpw}{0.25\linewidth}%
\newcommand{\psnrimg}[2]{\begin{tikzpicture}
  \node[inner sep=0, anchor=south west] (im) at (0,0) {\includegraphics[width=\cmpw]{#1}};
  \node[anchor=south east, fill=black, fill opacity=0.6, text opacity=1, text=white,
        font=\tiny\sffamily, inner sep=1.2pt, rounded corners=1pt] at ([shift={(-1pt,1pt)}]im.south east) {#2};
\end{tikzpicture}}%
\newcommand{\rowlabel}[1]{\rotatebox{90}{\makebox[\cmpw]{\scriptsize #1}}}%
\begin{tabular}{@{}c@{\hspace{2pt}}cccc@{}}
& \scriptsize Full view & \scriptsize Photo (DSLR) & \scriptsize 3DGS & \scriptsize \ours{} \\[1pt]
\rowlabel{Tile} & \includegraphics[height=\cmpw]{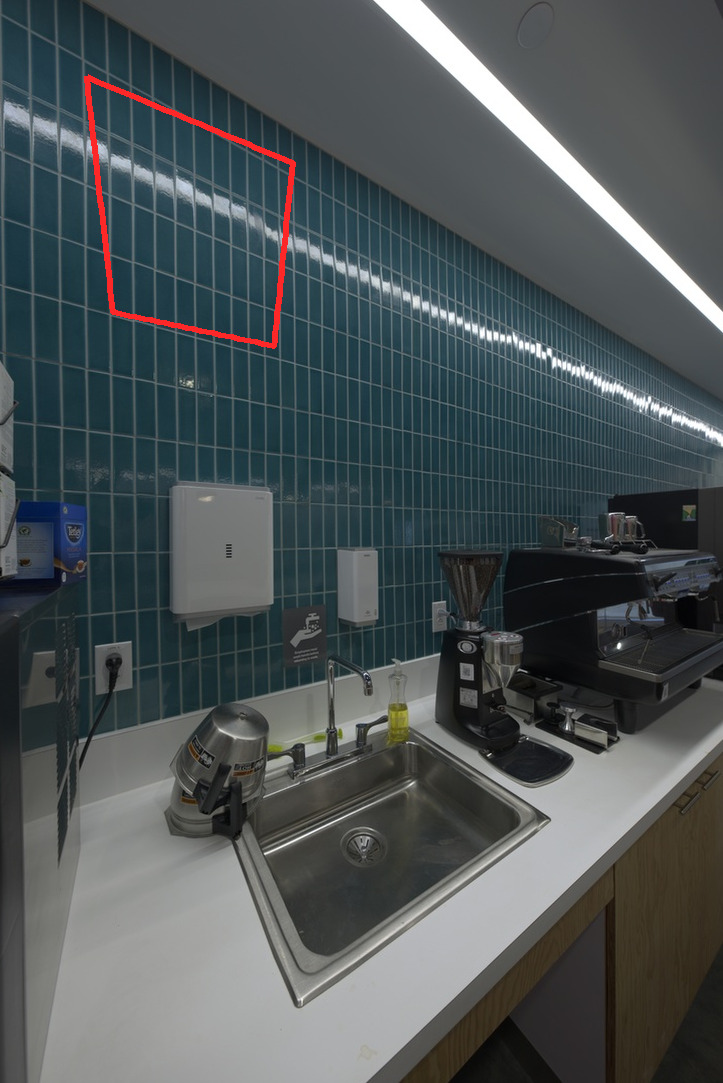} & \includegraphics[width=\cmpw]{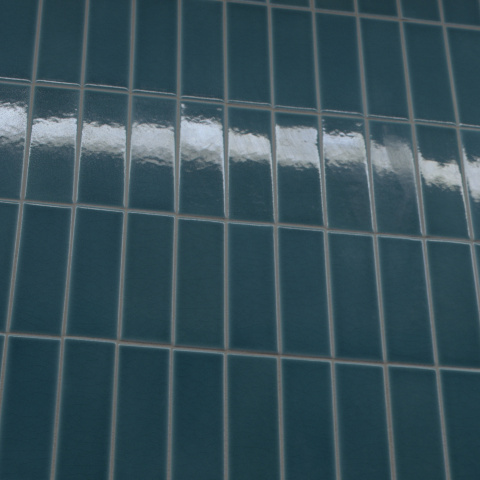} &
  \includegraphics[width=\cmpw]{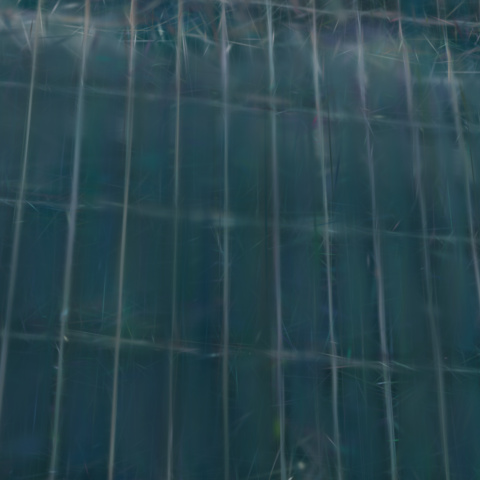} & \includegraphics[width=\cmpw]{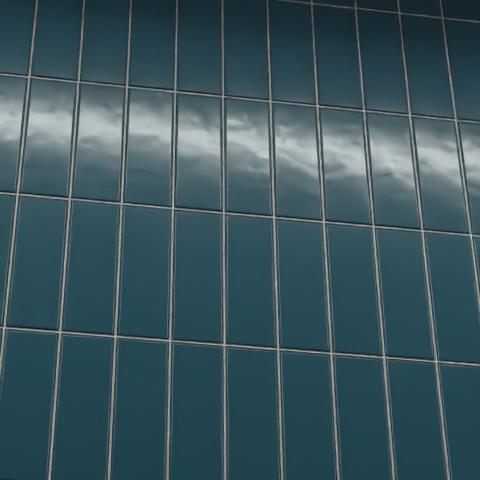} \\
\rowlabel{Concrete floor} & \includegraphics[height=\cmpw]{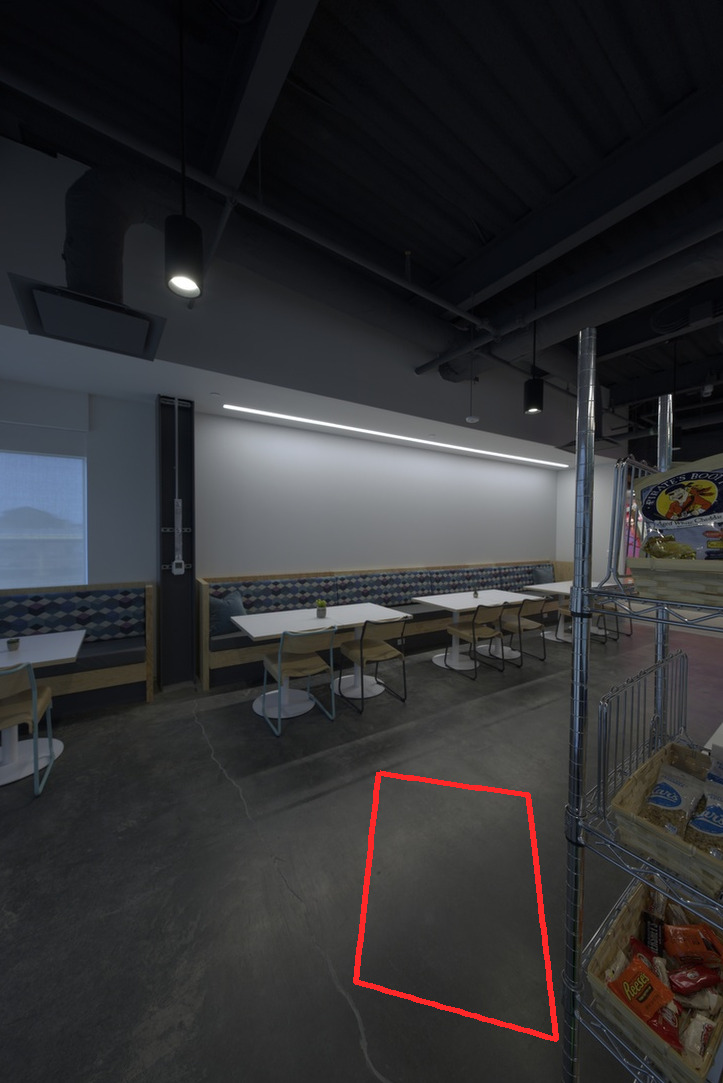} & \includegraphics[width=\cmpw]{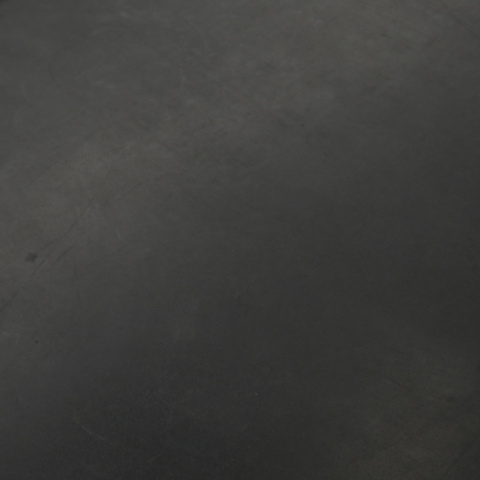} &
  \includegraphics[width=\cmpw]{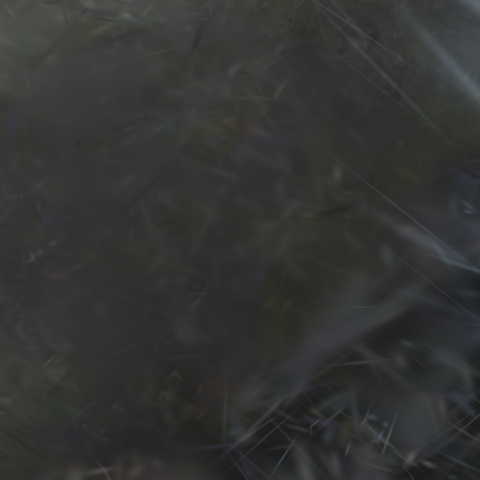} & \includegraphics[width=\cmpw]{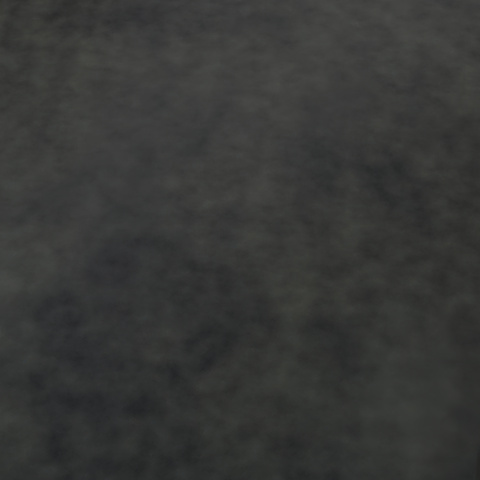} \\
\end{tabular}
\caption{Texture detail at $4\times$ zoom in held-out views of the Eyeful Tower kitchen, rendered from
the full-resolution cameras. 3DGS, trained on the same 24 views, breaks
up into elongated Gaussians away from its training cameras, whereas our shader programs remain sharp at any zoom level,
including the grout lines, the highlights on the glazed tiles, and the speckles on the floor.}
\label{fig:texzoom}
\end{figure}

\paragraph{Texture at close range.} Since our textures are shader programs that can be evaluated at any resolution, rather than values stored at a fixed resolution, they remain sharp when zoomed in from cameras far from the training views, in contrast to 3D Gaussian splats, which look inaccurate at close range (\cref{fig:texzoom}).

\subsection{Applications}
\label{sec:application}

\paragraph{Scene editing.}
A reconstruction results in one editable scene program. 
We can change its parameters and re-render the scene. 
In the lighting editing example shown in \cref{fig:teaser}, the effect of each change follows from the fitted geometry and materials without additional work: (d) the low sun casts a bright patch across the counter and a stool, and its indirect light warms the room; (e) the colored bulbs tint the counter red, green, and blue along its length; and (f) with only the bathroom light on, light reaches down the hall floor while the kitchen becomes almost dark.

\begin{figure}[t]
\centering
\setlength{\tabcolsep}{1pt}%
\renewcommand{\arraystretch}{0.6}%
\begin{tabular}{@{}ccc@{}}
\scriptsize (a) Generated input & \scriptsize (b) Ours & \scriptsize (c) Ours, relit at night \\[1pt]
\includegraphics[width=0.327\linewidth]{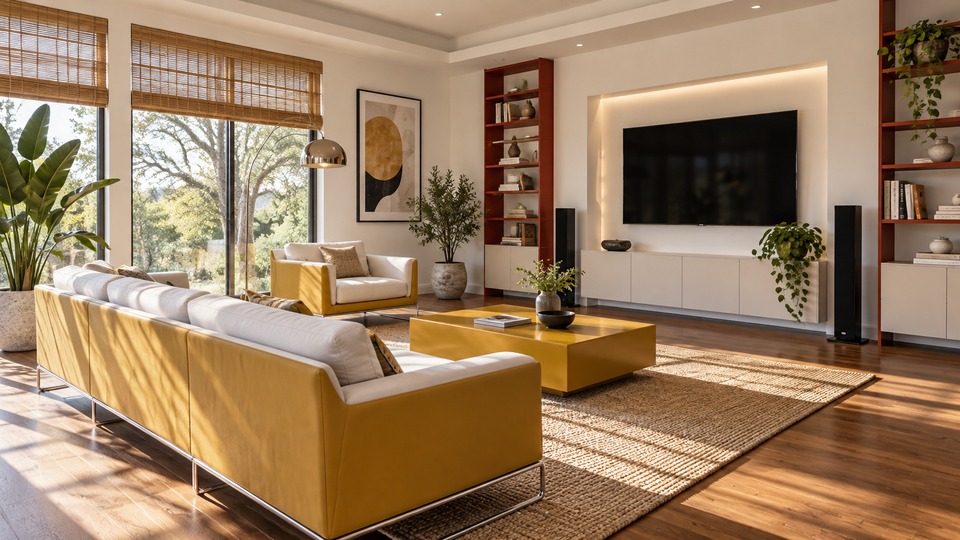} &
\includegraphics[width=0.327\linewidth]{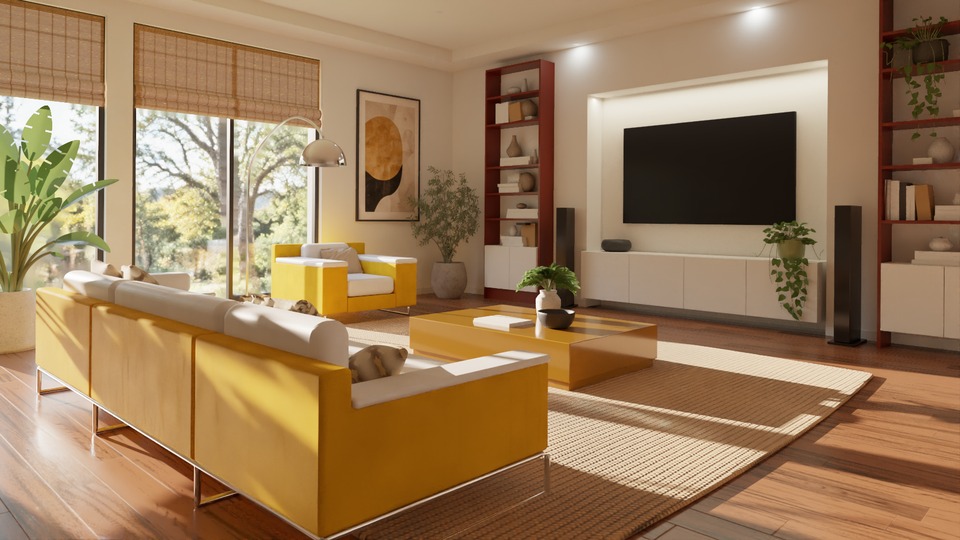} &
\includegraphics[width=0.327\linewidth]{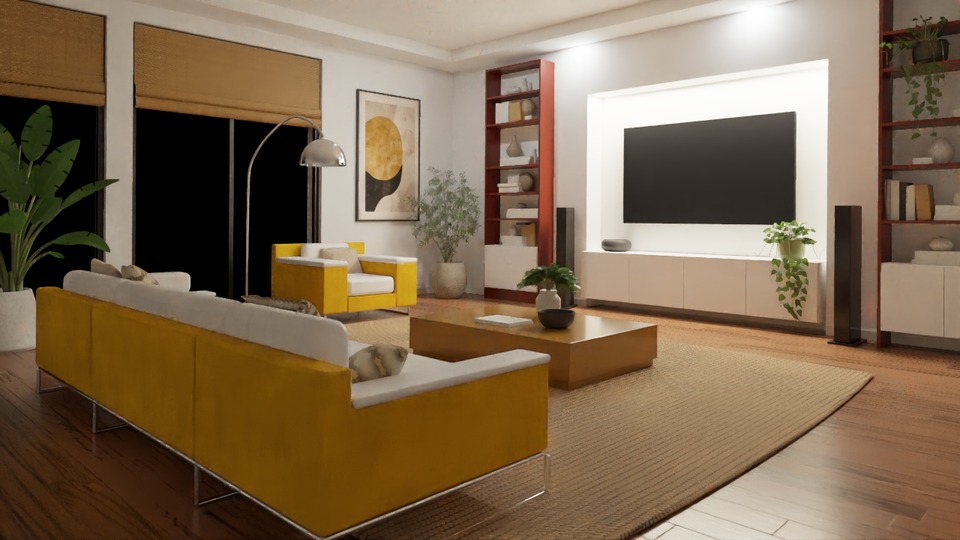} \\
\end{tabular}
\caption{Reconstruction from a single generated image. (a)~Image generated by a diffusion model; (b)~scene reconstructed by \ours{} and rendered from the estimated camera; (c)~the same scene relit at night with only the interior lights on.}
\label{fig:genimg}
\end{figure}

\paragraph{Reconstruction from a single generative image.}
We also run \ours{} on a single AI-generated image of a living room (\cref{fig:genimg}). Such an image may be physically inconsistent, so we do not ask for an exact match. The agents are instead told to build a physically consistent scene that captures the full complexity of the image. Where the image violates physical consistency, for example through shadows from two suns or mismatched reflections, they choose the most plausible interpretation and record the inconsistency, rather than contorting geometry or lights to reproduce it. 

\subsection{Ablations}
\label{sec:ablation}

\begin{figure}[t]
\centering
\setlength{\tabcolsep}{1pt}%
\renewcommand{\arraystretch}{0.6}%
\setlength{\cmpw}{0.31\linewidth}%
\newcommand{\psnrimg}[2]{\begin{tikzpicture}
  \node[inner sep=0, anchor=south west] (im) at (0,0) {\includegraphics[width=\cmpw]{#1}};
  \node[anchor=south east, fill=black, fill opacity=0.6, text opacity=1, text=white,
        font=\tiny\sffamily, inner sep=1.2pt, rounded corners=1pt] at ([shift={(-1pt,1pt)}]im.south east) {#2};
\end{tikzpicture}}%
\newcommand{\rowlabel}[1]{\rotatebox{90}{\makebox[\cmpw]{\scriptsize #1}}}%
\begin{tabular}{@{}c@{\hspace{2pt}}ccc@{}}
& \scriptsize Photo & \scriptsize w/o diff.\ rendering & \scriptsize \ours{} \\[1pt]
\rowlabel{Island (fit view)} & \includegraphics[width=\cmpw]{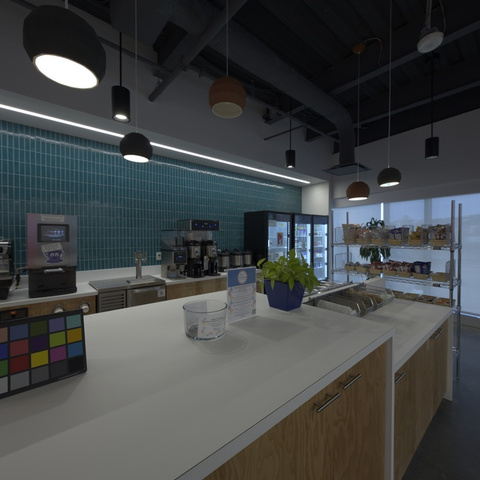} &
  \includegraphics[width=\cmpw]{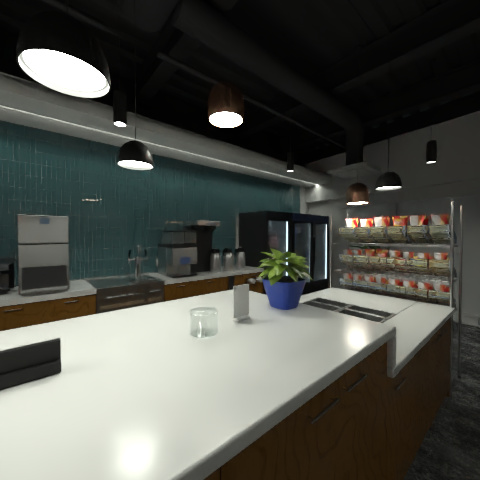} & \includegraphics[width=\cmpw]{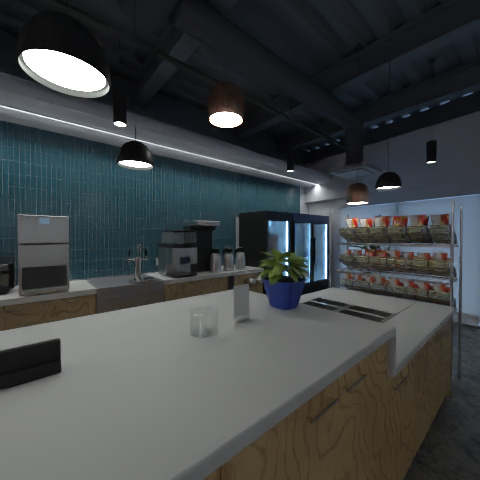} \\
\end{tabular}
\caption{The Eyeful Tower kitchen island with and without the gradient-based material and light fits.}
\label{fig:nodiff}
\end{figure}

\paragraph{Differentiable rendering.} On the Eyeful Tower kitchen we evaluate the effect of our gradient-based fit tools, by disabling the use of such tools during reconstruction. Without the gradient-based fits, PSNR drops from 20.5 to 17.3\,dB on average over four fitting views, with the largest drop on the kitchen island (19.3 to 13.5\,dB, \cref{fig:nodiff}).

\begin{figure}[t]
\centering
\setlength{\tabcolsep}{1pt}%
\renewcommand{\arraystretch}{0.6}%
\setlength{\cmpw}{0.31\linewidth}%
\newcommand{\rowlabel}[1]{\rotatebox{90}{\makebox[\cmpw]{\scriptsize #1}}}%
\begin{tabular}{@{}c@{\hspace{2pt}}ccc@{}}
& \scriptsize Photo & \scriptsize Direct only & \scriptsize Full (direct + indirect) \\[1pt]
\rowlabel{Kitchen seating} & \includegraphics[width=\cmpw]{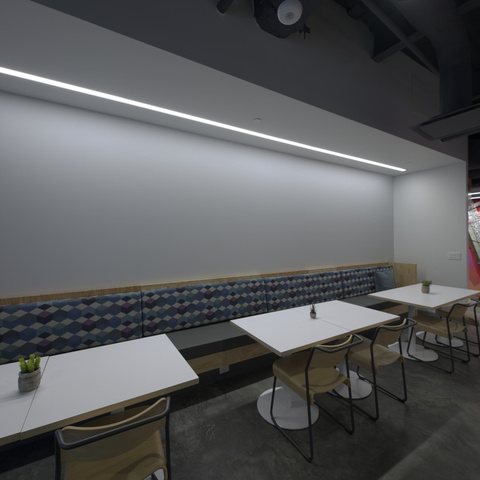} &
  \includegraphics[width=\cmpw]{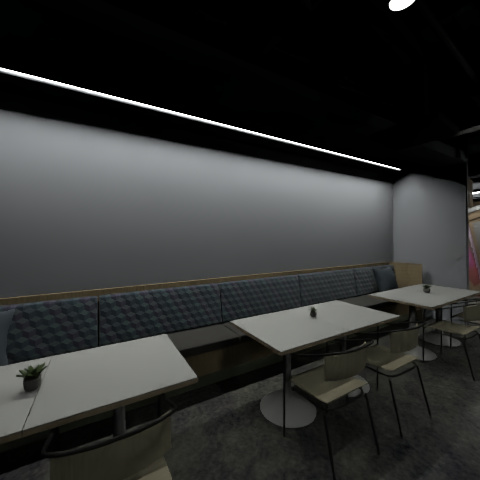} & \includegraphics[width=\cmpw]{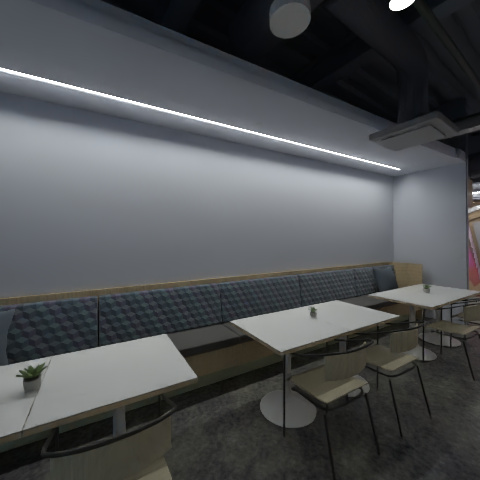} \\
\rowlabel{Bedroom (held out)} & \includegraphics[width=\cmpw]{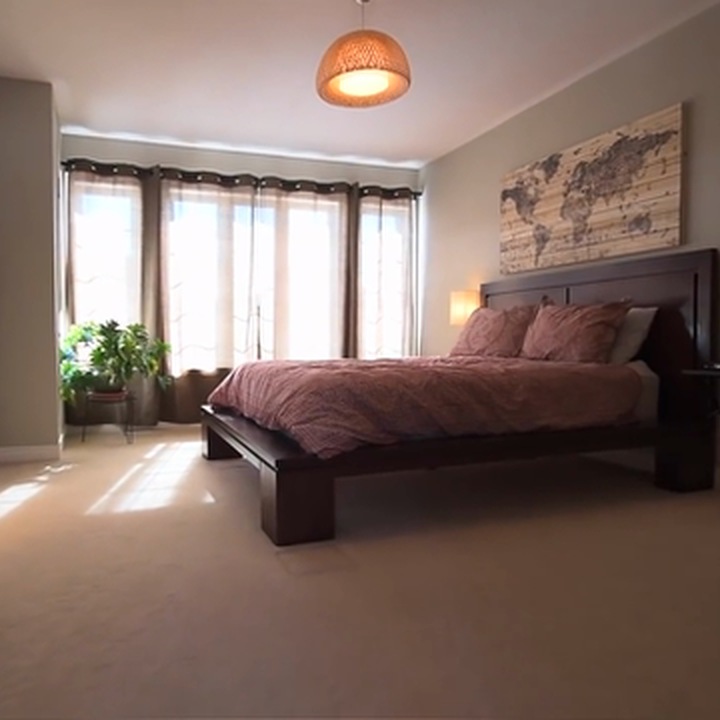} &
  \includegraphics[width=\cmpw]{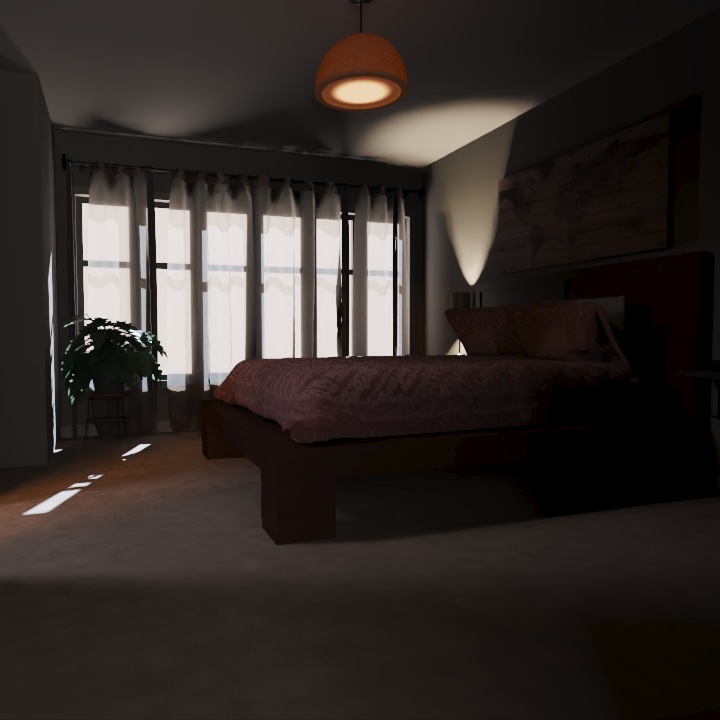} & \includegraphics[width=\cmpw]{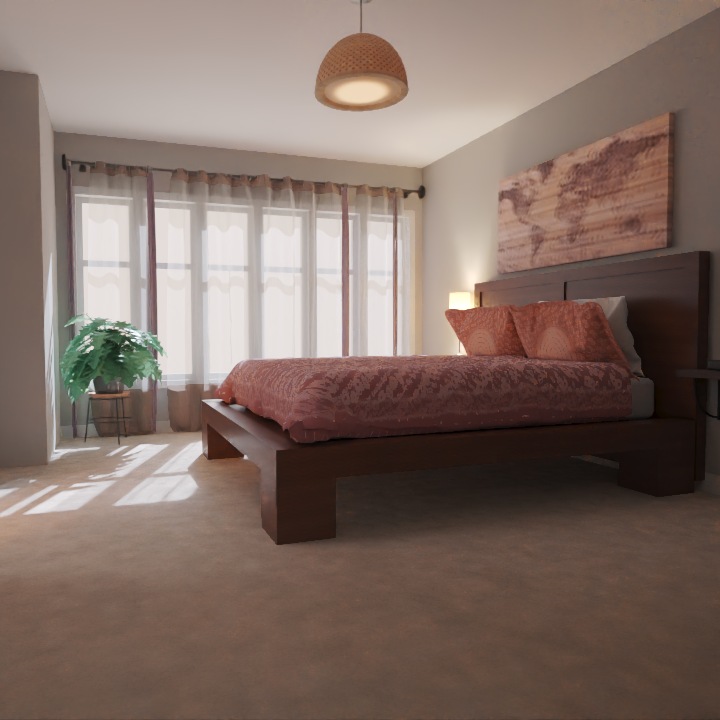} \\
\end{tabular}
\caption{Our reconstructions rendered with direct light only and with full light transport, next to the photo: the seating area of the Eyeful Tower kitchen (top) and a held-out view of house tour C (bottom). Without indirect light the ceiling, the walls, and everything outside the sun patches go dark.}
\label{fig:gi}
\end{figure}

\paragraph{Path tracing.} Rasterization shades each surface point with direct light only and therefore omits indirect illumination, which is essential for a realistic appearance. Rendering our final scenes with direct light only shows what this misses (\cref{fig:gi}): indirect light carries 20--32\% of the light reaching the camera in the Eyeful Tower kitchen and 68\% in the sunlit bedroom of house tour C, where sunlight reaches most of the room only after bouncing off the floor and walls. If indirect light were ignored during fitting, the albedos and light powers would be overestimated to compensate for the missing light; our differentiable renderer is therefore a path tracer that optimizes through the full light transport.

\begin{figure}[t]
\centering
\setlength{\tabcolsep}{1pt}%
\renewcommand{\arraystretch}{0.6}%
\begin{tabular}{@{}ccc@{}}
\scriptsize Photo & \scriptsize SpongeCake curtain & \scriptsize Semi-transparent sheet \\[1pt]
\includegraphics[width=0.32\linewidth]{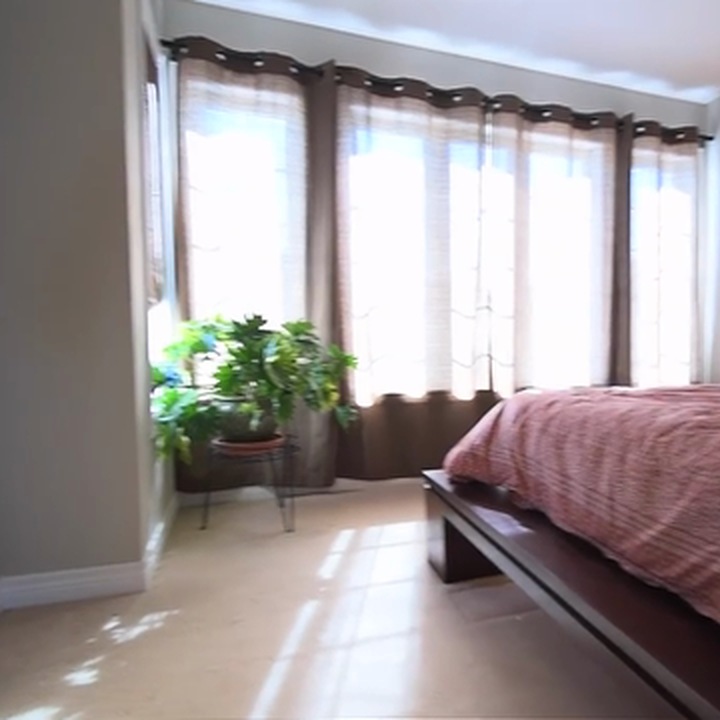} &
\includegraphics[width=0.32\linewidth]{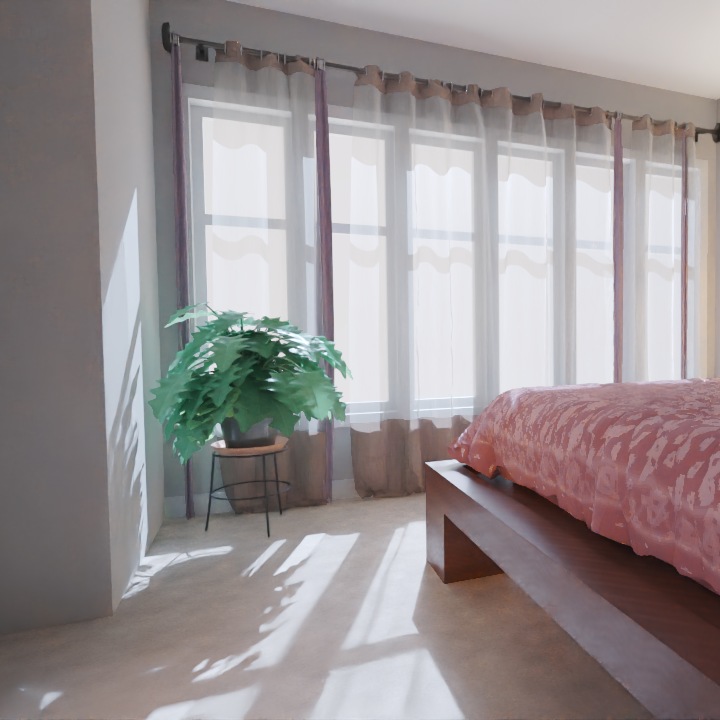} &
\includegraphics[width=0.32\linewidth]{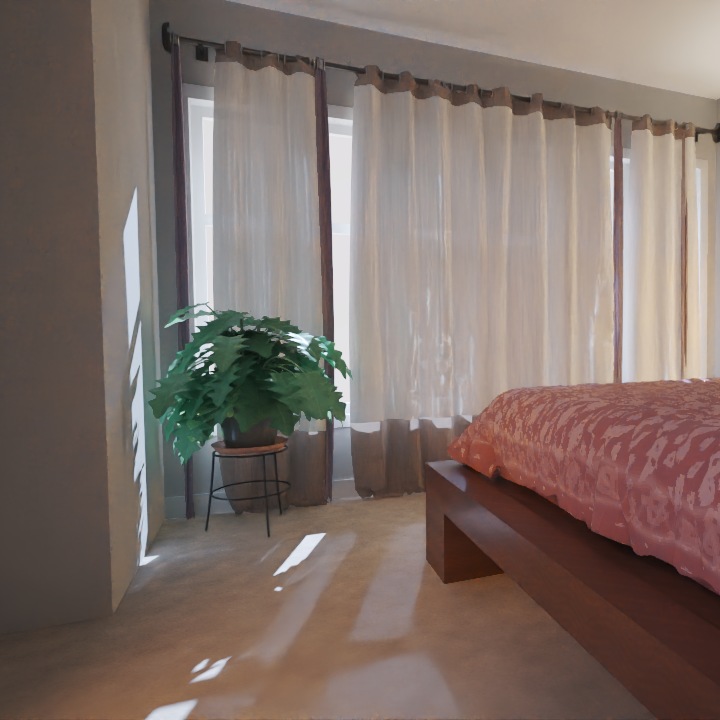} \\
\end{tabular}
\caption{House tour C with the fitted SpongeCake curtain fabric and with a semi-transparent sheet; nothing else changed or refitted.}
\label{fig:curtain}
\end{figure}

\paragraph{Material models.} Replacing the SpongeCake curtain fabric of house tour C with a semi-transparent sheet (diffuse base, 50\% straight-through transmission, no forward scattering or open weave) without refitting renders the curtains as milky panels that hide the window frames and weaken the sun patches on the floor (\cref{fig:curtain}). PSNR drops from 16.6 to 13.7\,dB in this view and from 18.6 to 15.2\,dB in a held-out view.

\paragraph{Running time.} \Cref{tab:runtime} breaks down the busy wall-clock time of the ScanNet++ office reconstruction. On our single-GPU workstation all GPU jobs are serialized, whereas agents may reason in parallel; the 18.6\% is wall-clock time, independent of how many agents reason at once.

\begin{table}[t]
\centering
\caption{Wall-clock breakdown (ScanNet++ office).}
\label{tab:runtime}
\small
\begin{tabular}{@{}lr@{}}
\toprule
Activity & Share \\
\midrule
GPU: gradient-based optimization & 59.6\% \\
GPU: forward rendering & 18.7\% \\
Agent reasoning & 18.6\% \\
CPU tools & 3.0\% \\
\bottomrule
\end{tabular}
\end{table}

\section{Discussion and Conclusion}
\label{sec:conclusion}

\paragraph{Limitations and future work.}
Our pipeline is costly: a scene typically takes 8--12 hours and about 300M input tokens, mostly read from the prompt cache.
The shape programs that agents build are often coarse and limited by the model's capability, while generated geometry is hard to edit or to assign editable materials, which limits asset quality.
Better mesh generators, cheaper fits, or a fine-tuned expert model might help.

\paragraph{Conclusion.}
We presented \ours, an agentic reconstruction framework that divides the work between VLM agents and a differentiable path tracer. The agents write and revise a scene program, and the differentiable path tracer fits its continuous parameters and returns feedback that tells the agents what to revise.
Our method produces a high-fidelity scene that supports edits without refitting. 

\clearpage
\section*{LLM Usage Statement}
The agents in \ours\ are LLMs; \cref{sec:experiments} names the models used. In preparing this work, OpenAI Codex and Anthropic Claude assisted with writing and debugging code, running experiments, restructuring the manuscript, surveying related work, and preparing the LaTeX source. The authors reviewed all AI-assisted content and take responsibility for it.
{
    \small
    \bibliographystyle{ieeenat_fullname}
    \bibliography{main}
}

\clearpage
\appendix
\renewcommand{\maketitlesupplementary}{%
  \twocolumn[{\centering\Large\bfseries Supplementary Material\par\vspace{1.5em}}]}
\maketitlesupplementary

\section{Asset statistics}
\label{sec:supp_assets}
We count the objects and materials of every reconstructed scene: the two Eyeful Tower scenes of
the main paper and the six ScanNet++ scenes (the office \texttt{c50d2d1d42} of the main paper and the five scenes
of \cref{sec:supp_scannetpp}). The counts are scripted from each frozen scene: its provider is loaded with the final
parameters, and objects and materials are counted as the renderer receives them (\cref{tab:supp_assets}).
\begin{table}[t]\centering\footnotesize
\setlength{\tabcolsep}{4pt}
\begin{tabular}{lrrr}\toprule
Scene & Programs & Image-to-3D & Other \\\midrule
\multicolumn{4}{l}{\emph{Eyeful Tower}} \\
Kitchen & 29 & 0 & 13 \\
Apartment & 131 & 3 & 0 \\\midrule
\multicolumn{4}{l}{\emph{ScanNet++}} \\
\texttt{c50d2d1d42} & 42 & 0 & 0 \\
\texttt{67d702f2e8} & 96 & 0 & 0 \\
\texttt{bde1e479ad} & 140 & 0 & 0 \\
\texttt{5ee7c22ba0} & 48 & 0 & 0 \\
\texttt{45b0dac5e3} & 48 & 3 & 1 \\
\texttt{6115eddb86} & 93 & 0 & 0 \\\bottomrule
\end{tabular}
\caption{Geometry sources per scene. \emph{Programs}: parametric objects, each built by a shape program;
\emph{Image-to-3D}: SAM~3D meshes.}
\label{tab:supp_assets}
\end{table}
The image-to-3D meshes are two plush toys and a throw (apartment) and three robes (\texttt{45b0dac5e3}); the cloth is the
towel of \texttt{45b0dac5e3}. All materials are OpenPBR except 22 in the kitchen, which use
falcor2's standard material. Each run also keeps an inventory of the items seen in the photos. The modelled share
is 142 of 167 items in \texttt{67d702f2e8}, 57 of 68 in \texttt{bde1e479ad}, 61 of 69 in \texttt{5ee7c22ba0},
92 of 106 in \texttt{45b0dac5e3}, 114 of 131 in \texttt{6115eddb86} and 135 of
174 in the Eyeful apartment; most of the remaining items are replaced by simpler stand-ins, and the rest are skipped.

\section{Evaluation on ScanNet++}
\label{sec:supp_scannetpp}
Each of our scenes was reconstructed from the DSLR training frames of its ScanNet++ capture (dataset COLMAP poses)
under a 12\,h budget; the held-out test images were opened only after the scene was frozen. \Cref{tab:supp_scannetpp}
compares it with released reconstruction methods on the same five scenes, and \cref{fig:supp_vis} shows held-out
views.

\emph{Geometry} is scored against the laser scan (\texttt{mesh\_aligned\_0.05}) by one script for every method: 200k
area-uniform samples inside a 15\,cm envelope of the scan, Chamfer distance (CD), F-score at 10\,cm and normal
consistency (NC). Methods whose output is a set of Gaussians are scored on the Gaussian centres, which carry no normals
(NC omitted).

\emph{Images} are scored by PSNR over the non-anonymised pixels and LPIPS (AlexNet), with no per-view colour
correction. Ours is evaluated on the DSLR test views at 1752$\times$1168. 3DGS and PGSR are retrained on
the same DSLR training frames and scored on the same test views. The methods marked $^\dagger$ do not reach 15\,dB on any
input we have, so for them we report the scores of an external run on the iPhone video of the same scenes (all posed
iPhone frames with the dataset cameras, 8 held-out iPhone frames per scene, 5 for \texttt{bde1e479ad}), rescored with
our image script; their geometry comes from that run as well.

\providecommand{\third}[1]{\cellcolor{yellow!30}#1}
\begin{table}[t]\centering\footnotesize
\setlength{\tabcolsep}{3pt}
\begin{tabular}{lrrrrr}\toprule
Method & PSNR$\uparrow$ & LPIPS$\downarrow$ & CD$\downarrow$ & F@10$\uparrow$ & NC$\uparrow$ \\\midrule
\ours{} & \third{21.36} & \third{0.236} & \second{3.19} & \second{0.922} & \best{0.848} \\
3DGS & \best{24.60} & \best{0.199} & \third{5.28} & \third{0.852} & -- \\
PGSR & \second{24.30} & \second{0.206} & 7.32 & 0.843 & \third{0.779} \\
GenRecon & 12.17 & 0.513 & 6.05 & 0.846 & \second{0.821} \\
FIRE3D & 11.67 & 0.596 & 5.52 & 0.841 & 0.749 \\
COLMAP MVS & 6.89 & 0.703 & 25.07 & 0.497 & 0.448 \\
Pi3-X & 14.57 & 0.636 & \best{2.28} & \best{0.975} & -- \\
\bottomrule\end{tabular}
\caption{Mean over five ScanNet++ scenes (\texttt{67d702f2e8}, \texttt{bde1e479ad}, \texttt{5ee7c22ba0},
\texttt{45b0dac5e3}, \texttt{6115eddb86}); best, second and third best shaded red, orange and yellow. CD in cm.}
\label{tab:supp_scannetpp}
\end{table}
\begin{figure*}[t]\centering
\setlength{\cmpw}{0.246\textwidth}\setlength{\tabcolsep}{0.5pt}
\newcommand{\vc}[1]{\includegraphics[width=\cmpw]{fig/supp/#1}}
\begin{tabular}{cccc}
\scriptsize Ground truth & \scriptsize \ours{} & \scriptsize 3DGS & \scriptsize PGSR \\
\vc{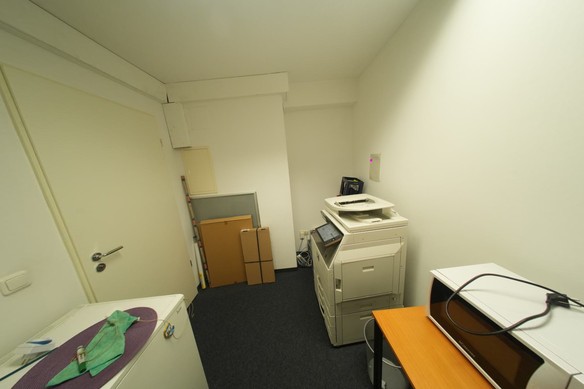} & \vc{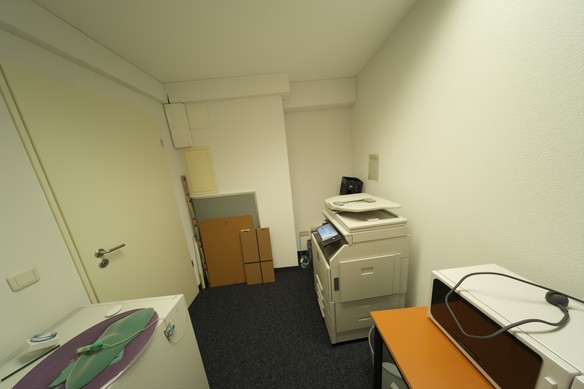} & \vc{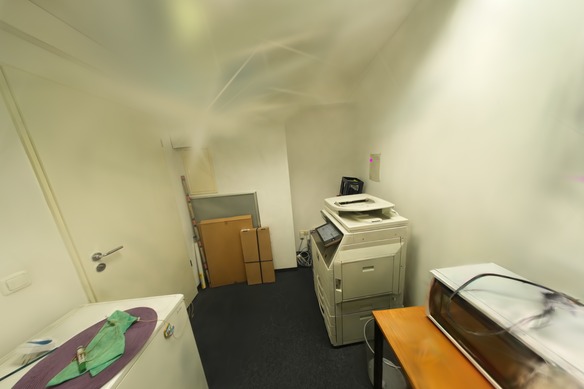} & \vc{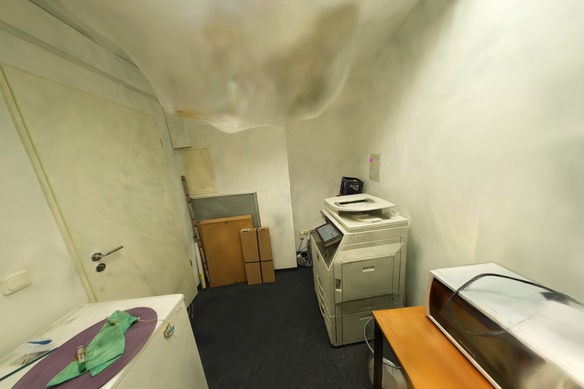} \\
\vc{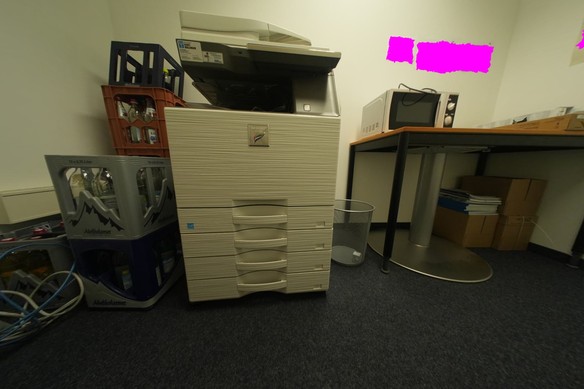} & \vc{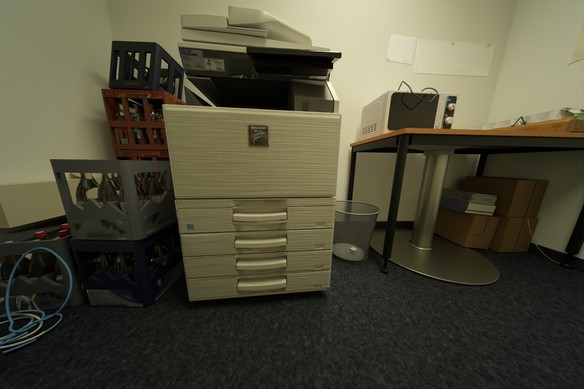} & \vc{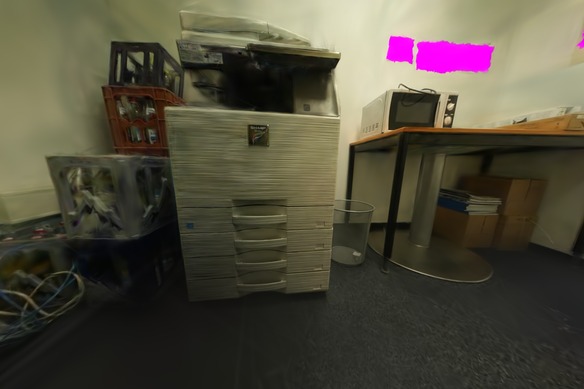} & \vc{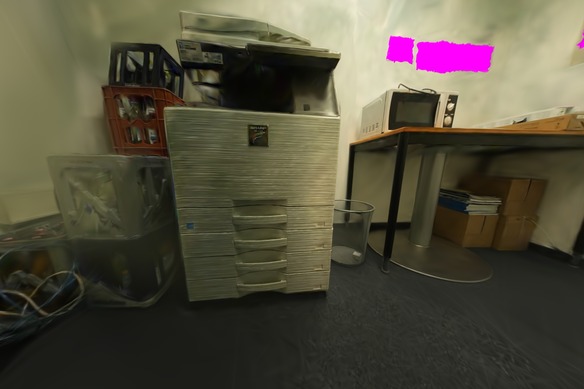} \\
\scriptsize GenRecon & \scriptsize FIRE3D & \scriptsize COLMAP MVS & \scriptsize Pi3-X \\
\vc{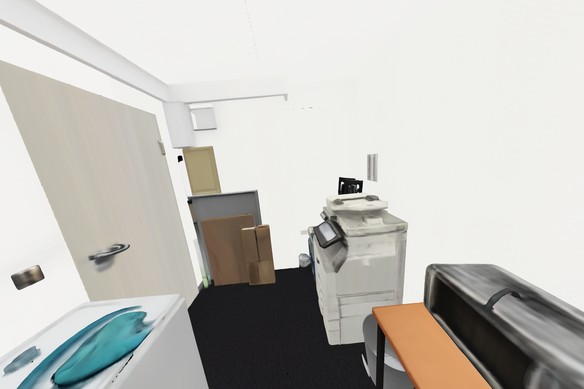} & \vc{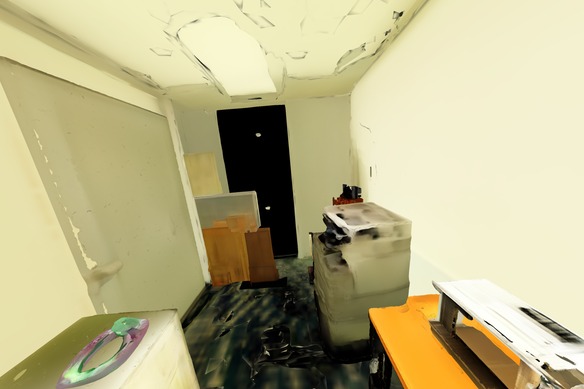} & \vc{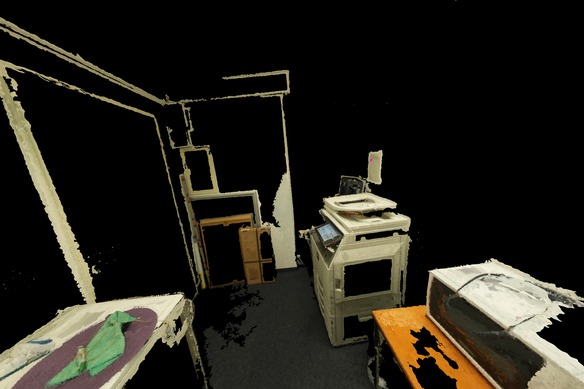} & \vc{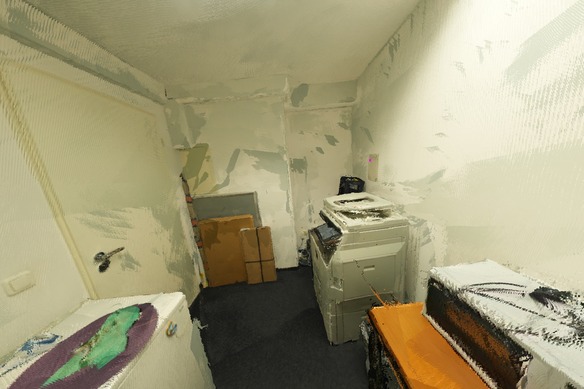} \\
\vc{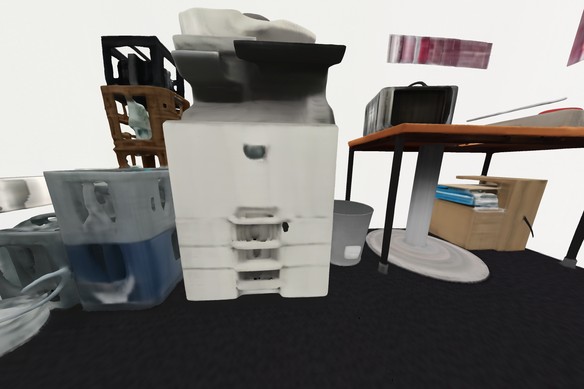} & \vc{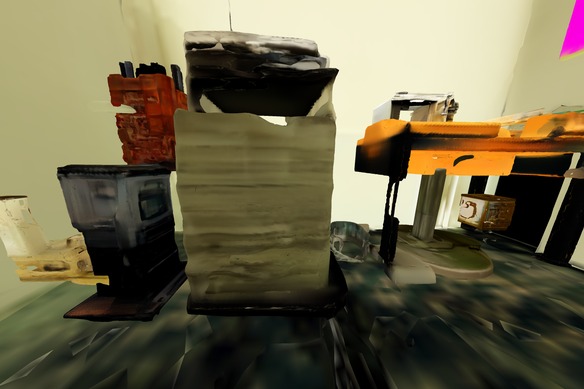} & \vc{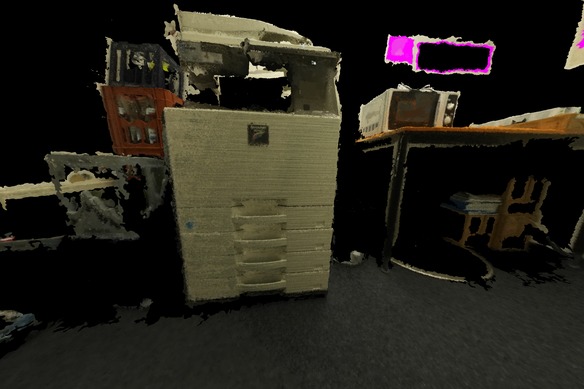} & \vc{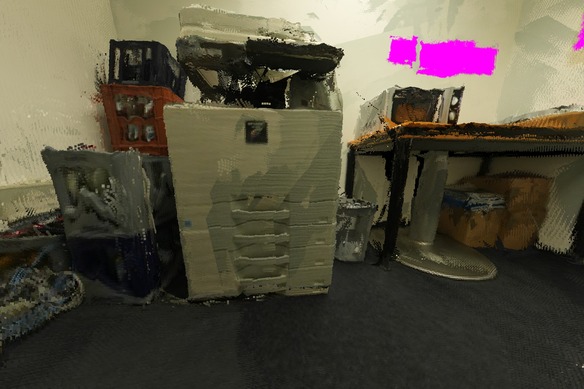} \\
\end{tabular}
\caption{Visual comparison for \cref{tab:supp_scannetpp}: held-out test views.}
\label{fig:supp_vis}
\end{figure*}

\section{Kick-start prompt}
\label{sec:supp_prompt}
The coordinator receives one generic prompt; nothing in it is specific to a scene apart from the input path. The
template for dataset captures:
\begin{lstlisting}
reconstruct, with the scene-refinement skill, the room in the video frames "path\to\dataset" as a new scene.
The frames are REAL: they are a clip from an actual house tour produced by real camera, hence every lighting, geometry or material effect can be physically explained and expressed by the renderer; build one physically consistent scene that agrees with the views.
Aim for the highest realism across all views, not only the first frame, and make sure that every detail matches, especially the complicated textures and materials. Never introduce any view dependent "hacks": your final output should be an ultra-realistic 3D scene.
Use a workflow / subagents for the exploration, with you as coordinator.
Time budget: X hours.
\end{lstlisting}

\section{Time and cost}
\label{sec:supp_cost}
\Cref{tab:supp_cost} lists the tokens summed over the coordinator and all subagent transcripts (each response
counted once), with the cost at each model's list prices per million tokens (Fable 5.2: input \$8, output \$40, cache
read \$0.20, cache write \$10 / \$16; Opus 5.5: input \$4, output \$20, cache read \$0.20, cache write \$5 / \$8).
\begin{table}[t]\centering\footnotesize
\setlength{\tabcolsep}{1.8pt}
\begin{tabular}{llrrrrr}\toprule
Scene & Model & Cache & Cache & Uncached & Output & Cost \\
 & & read (M) & write (M) & input & (M) & \\\midrule
\texttt{67d702f2e8} & Fable 5.2 & 541.2 & 16.9 & 4,950 & 6.9 & \$562 \\
\texttt{bde1e479ad} & Fable 5.2 & 384.5 & 8.0 & 2,994 & 3.8 & \$315 \\
\texttt{5ee7c22ba0} & Fable 5.2 & 448.0 & 12.3 & 4,082 & 5.3 & \$437 \\
\texttt{45b0dac5e3} & Fable 5.2 & 529.0 & 11.6 & 4,510 & 5.1 & \$431 \\
\texttt{6115eddb86} & Fable 5.2 & 546.0 & 14.7 & 4,424 & 5.6 & \$487 \\\midrule
House Tour A & Opus 5.5 & 382.7 & 5.6 & 4,130 & 1.7 & \$140 \\
House Tour B & Opus 5.5 & 449.6 & 15.2 & 3869 & 0.3 & \$177 \\
House Tour C & Opus 5.5 & 369 & 22.8 & 2013 & 0.8 & \$201 \\
\bottomrule\end{tabular}
\caption{Token usage and cost per scene, at the list prices of each model. House tours: the first hands-off round.}\label{tab:supp_cost}
\end{table}

\begin{figure*}[t]\centering
\includegraphics[width=\textwidth]{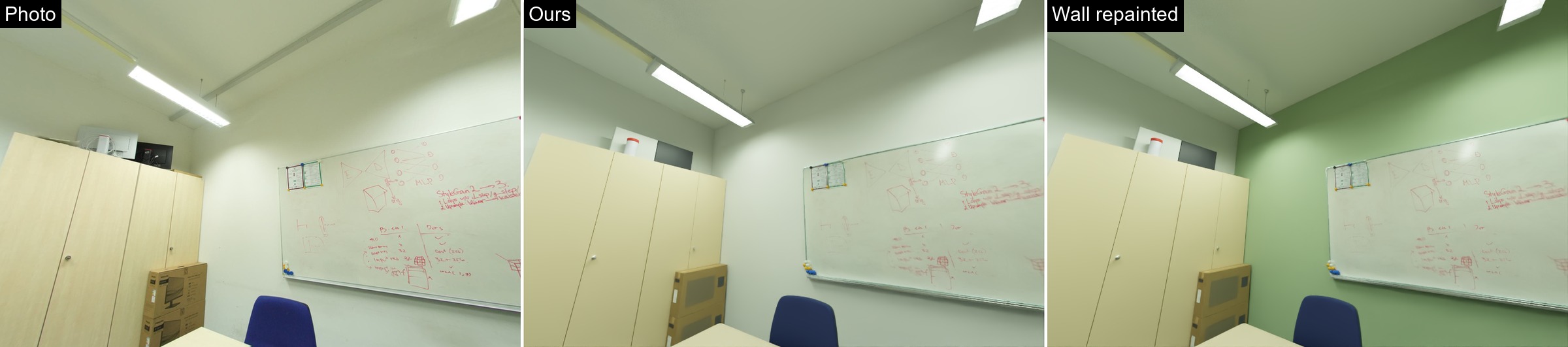}
\caption{\textbf{Material editing on the ScanNet++ office} (held-out test view). Reference photo, our reconstruction
from the same camera, and the wall behind the whiteboard repainted sage green (OpenPBR, base color changed only). The
edit is re-rendered with full path tracing under the reconstructed luminaires; the green paint also tints the light
bounced onto the neighboring wall, the ceiling and the cabinets.}
\label{fig:supp_edits}
\end{figure*}

\begin{figure*}[t]
\centering\setlength{\tabcolsep}{1pt}
\begin{tabular}{ccc}
\includegraphics[width=0.32\textwidth]{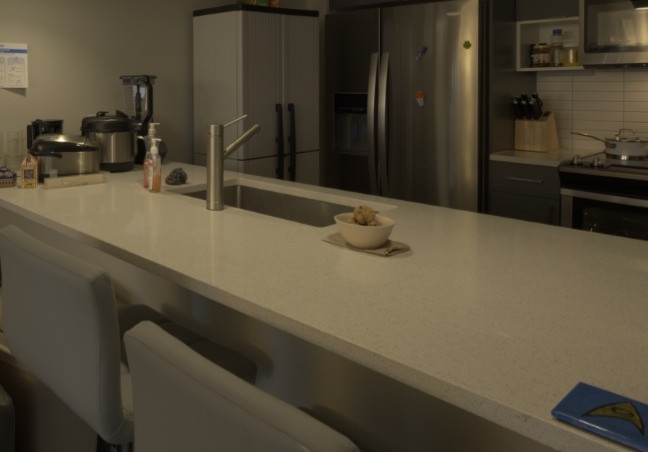} &
\includegraphics[width=0.32\textwidth]{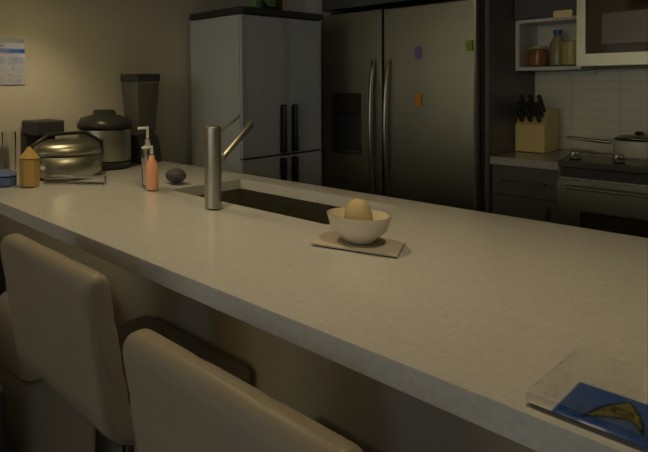} &
\includegraphics[width=0.32\textwidth]{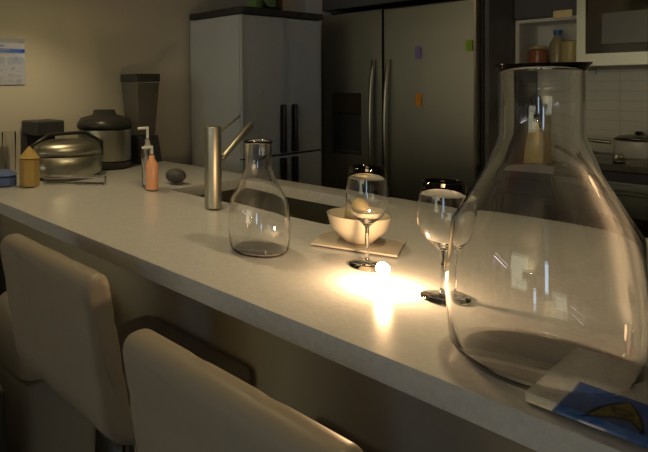} \\
\includegraphics[width=0.32\textwidth]{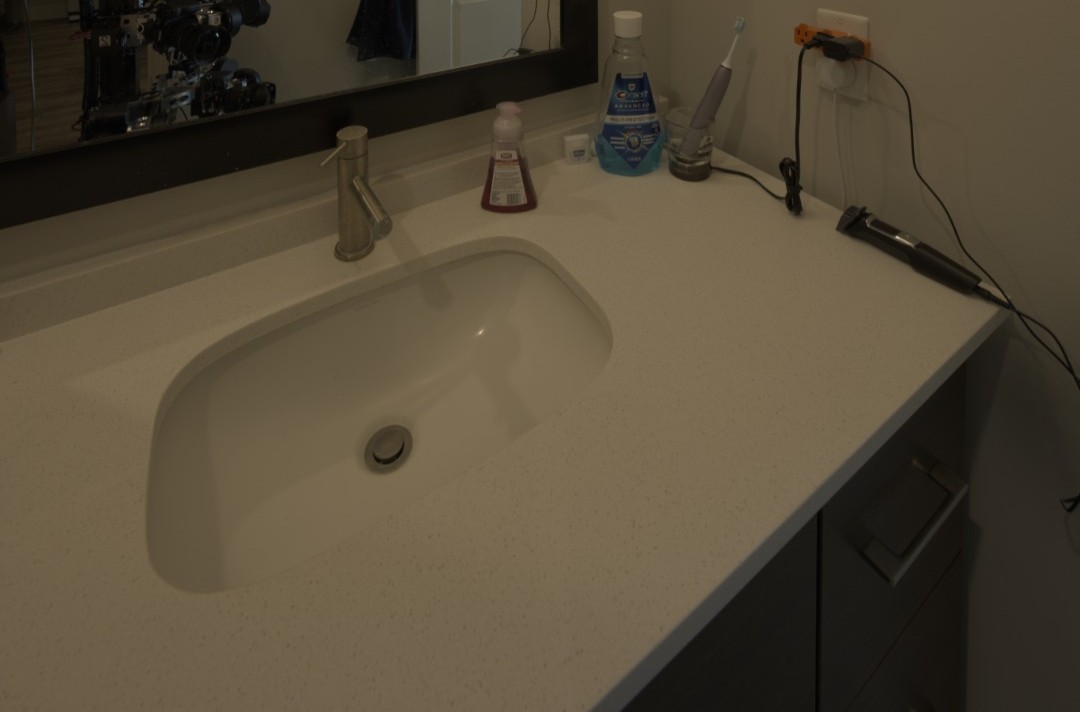} &
\includegraphics[width=0.32\textwidth]{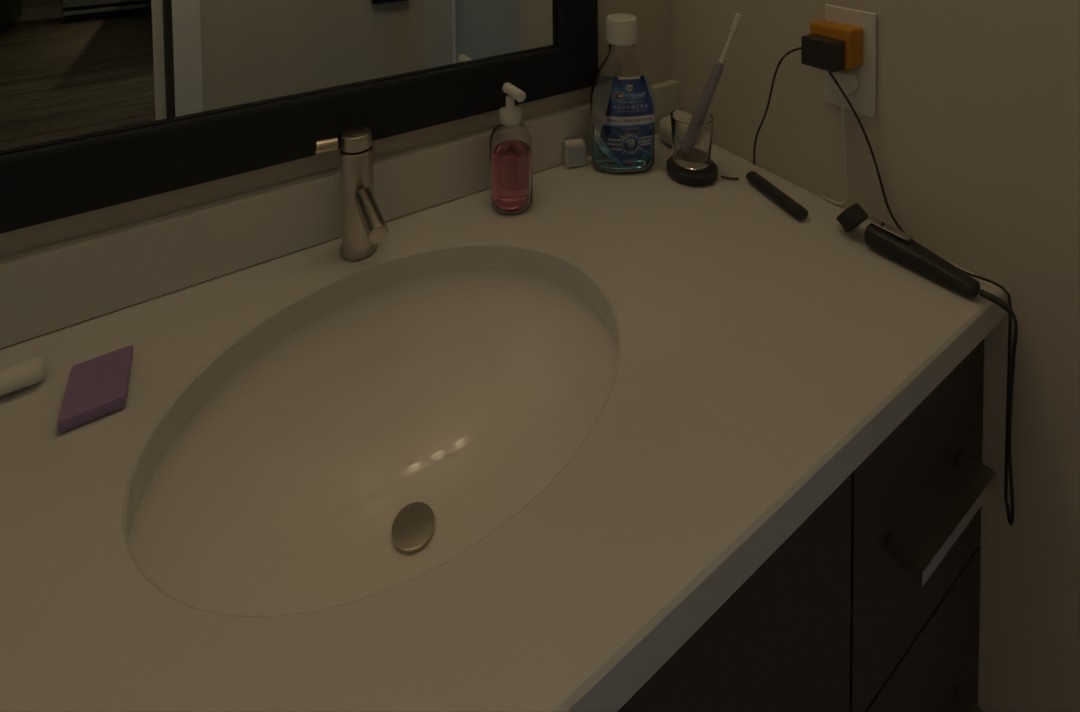} &
\includegraphics[width=0.32\textwidth]{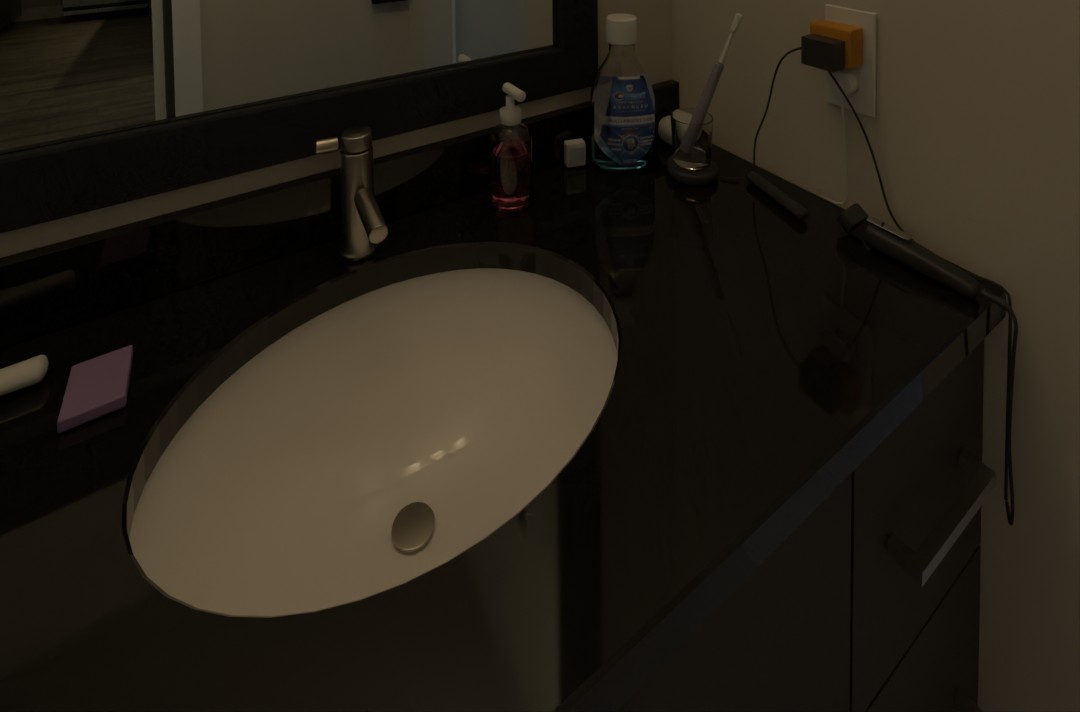} \\
Reference photo & Ours & Ours, edited
\end{tabular}
\caption{Edits of the apartment, each from the camera of a captured photo. Top: object insertion, glass carafes, wine
glasses and a small warm light on the kitchen counter. Bottom: material change, the vanity counter becomes polished black
stone.}
\label{fig:supp_edit_apt}
\end{figure*}

\section{Tool interface}
\label{sec:supp_tools}
The falcor2 MCP server exposes 37 tools. Examples of the ones that drive the differentiable renderer:
\begin{itemize}\setlength{\itemsep}{1pt}
\item \texttt{render\_manifest\_final}: path-traced, OptiX-denoised render of a scene version from any capture camera.
\item \texttt{rank\_manifest\_views}: renders the current state in every view and ranks the views by how far they are from the photos.
\item \texttt{fit\_manifest\_part\_parameters}: fits the parameters of one shape program part by part with PSDR (silhouettes and normals through the program's Jacobian).
\item \texttt{fit\_manifest\_pose}: refines rigid object poses with PSDR (silhouettes, shading and shadows).
\item \texttt{fit\_manifest\_vertices}: fits the vertices of selected meshes with PSDR.
\item \texttt{fit\_manifest\_appearance}: fits material and light parameters on image crops with PSDR.
\item \texttt{fit\_manifest\_multiview}: joint material and light fit over several full views.
\item \texttt{fit\_manifest\_texture\_statistics}: fits the parameters of a material program to texture statistics of rectified photo patches.
\end{itemize}

\paragraph{Example task card.}
A refinement card of the \texttt{67d702f2e8} run, written by the coordinator for a part-fitter subagent (one object);
lists and notes shortened:
\begin{lstlisting}
{
 "id": "r2-fit-se_chair_a",
 "round": "r2",
 "agent_type": "scene-part-fitter",
 "objective": "Part-fit office chair A (object se_chair_a, module seating, kind office).",
 "scope": {
  "objects": [
   "se_chair_a"
  ],
  "views": [
   "0108",
   "0002",
   "0048",
   "0160",
   "0120",
   "..."
  ],
  "held_out": [
   "0010",
   "0030",
   "0050",
   "0070",
   "0090",
   "0110",
   "0130",
   "0150"
  ],
  "materials": [],
  "lights": []
 },
 "inventory": [
  "seating.office_chair_a"
 ],
 "inputs": {
  "notes": "PSDR / differentiable-rasterizer multi-view part fit with fit_manifest_part_parameters (views entries {manifest, label_spec}; silhouette coverage + MoGe normals through the generator Jacobian; contact_free true on the object). [...] Known disagreement to settle: in the side views 0108 / 0002 the model sits 7-8 cm in front of the photo depth while 0048 / 0120 / 0160 agree to 1.4-3.5 cm. The chair is black against a light floor and walls: silhouettes are reliable, monocular depth on black fabric is not. [...]"
 },
 "budget": {
  "steps": 60,
  "gpu_minutes": 25
 },
 "deliverables": [
  "patch.json",
  "result.json",
  "review.jpg (photo | before | after)"
 ],
 "acceptance": "part IoU and normal error improve in the fit views and the close-up photo | before | after comparison is visibly closer in each; bound hits reported"
}
\end{lstlisting}

\paragraph{Example template feedback.}
Template feedback from the window part fit \texttt{r2-fit-ww\_window} (office, region lists shortened): the sash
thickness ended at its upper bound with the loss still pushing past it. The coordinator widened the range in the
generator; the refit \texttt{r7-fit-ww\_window2} reports \emph{released: dims/sash\_t (0.0765 inside 0.03 .. 0.10)}, with dims/sash\_proud at its max at a bound.
\begin{lstlisting}
{
 "keys_at_bounds": [
  {"key": "dims/sash_t", "value": 0.06, "bound": "max", "loss_still_pushes_past": true}
 ],
 "near_bounds": [
  "cover_t 0.008 (min 0.008)",
  "o_bar_w 0.019 (min 0.018)"
 ],
 "regions": [
  {"photo_shows": "ch1", "template_renders": "background", "pixels": 932, "fraction_of_view": 0.009, "bbox_reference_px": [434, 417, 631, 562]},
  {"photo_shows": "background", "template_renders": "ch1", "pixels": 282, "fraction_of_view": 0.002, "bbox_reference_px": [428, 139, 544, 149]}
 ],
 "normal_regions": [
  {"pixels": 1250, "median_angle_deg": 49.617, "photo_normal_world": [0.550, 0.550, 0.629], "template_normal_world": [0.959, 0.270, 0.019], "bbox_reference_px": [460, 337, 683, 598]},
  {"pixels": 819, "median_angle_deg": 61.315, "photo_normal_world": [0.509, 0.039, 0.860], "template_normal_world": [1.0, -0.029, 0.070], "bbox_reference_px": [581, 138, 639, 334]}
 ],
 "notes": [
  "sash_t max 0.06 is a generator clamp (DIMS bounds): the photos show more visible member depth in oblique views than a 60 mm sash gives (likely glazing rebate / putty line / frame rebate lip)",
  "round 2 pushes sash_proud past 0.03 and o_x_face below 0.14: the ranges of the layer separation are tight; o_x_face is also coupled to the inner frame back by min(o_x_face, frame back - 4 mm) (C0 kink)"
 ]
}
\end{lstlisting}

\paragraph{Example programs.}
The scene files (\cref{sec:supp_files}) include every shape program and material generator of the apartment scene,
in \texttt{scene/gen/} and \texttt{scene/mats/}. Two examples:
\begin{itemize}
\item \texttt{scene/gen/kitchen.py} (1,343 lines): the kitchen as one parametric module, covering the peninsula with its
sink cut-out and undermount basin, the wall run with range and microwave, the fridge, the reeded pantry cabinet, three
pendants and the counter items. \texttt{object\_geometry(p, name)} builds each object from its dimensions (world metres,
fixed topology, closed pieces kept 4\,mm apart), and \texttt{object\_defaults} returns the measured defaults, so the
part fit can differentiate every dimension.
\item \texttt{scene/mats/floor.py} (106 lines): the vinyl plank floor, i.e.\ the stock plank grain laid out on the
measured board pattern (plank width 0.151\,m, angle, offset, staggered rows) with an independent tone per board.
\texttt{procedural(scene, mat, pts, values)} returns the per-texel albedo, and \texttt{BINDINGS} lists the keys the
appearance fits may change. Its docstring records the library candidates it was compared with and why they were
rejected.
\end{itemize}

\section{Reconstruction trajectory}
\label{sec:supp_trajectory}
\begin{figure}[!ht]\centering\includegraphics[width=\columnwidth]{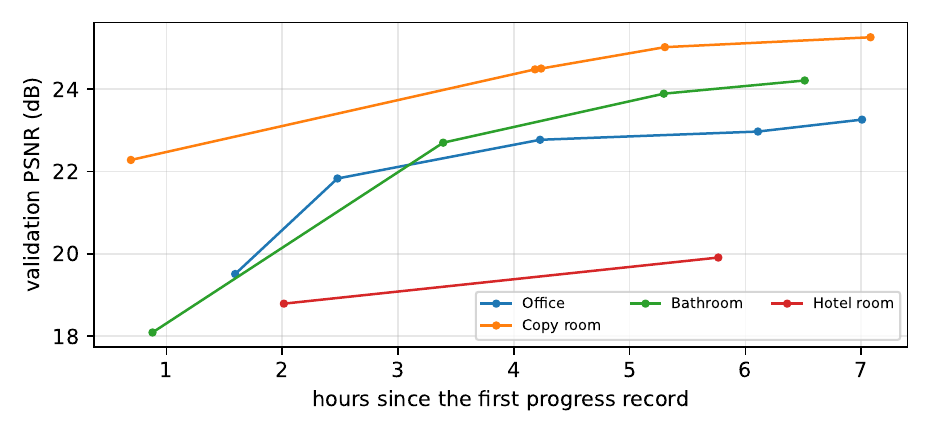}
\caption{Validation PSNR over a session}\label{fig:supp_trajectory}
\end{figure}
\Cref{fig:supp_trajectory} shows how the validation PSNR of four ScanNet++ runs rises over the session. Each run also
has a fast-forward video of every parameter version, available on the project page.\footnote{\href{https://xupaya.github.io/dragent/\#files}{\texttt{xupaya.github.io/dragent}}}

\section{Editing}
\label{sec:supp_videos}
Because every reconstruction is one physically based scene program, edits are changes of named parameters followed by
a full path-traced re-render (OptiX-denoised); nothing is composited in image space. In \cref{fig:supp_edits} the wall
behind the whiteboard of the ScanNet++ office \texttt{c50d2d1d42} gets its own paint material: its faces are split off
the room's single wall shape and only the base color of the new material is changed.

The apartment of the teaser figure is edited in the same way; \cref{fig:supp_edit_apt} shows two edits from the
cameras of captured photos. \emph{Object insertion:} two wine glasses and two glass carafes (surfaces of revolution with a
dielectric material) and a small warm point light are placed on the kitchen counter by casting rays from the camera.
\emph{Material change:} the quartz counter of the bathroom vanity becomes a polished black stone.

\section{Scene files}
\label{sec:supp_files}
\begin{figure}[!ht]\centering\includegraphics[width=\columnwidth]{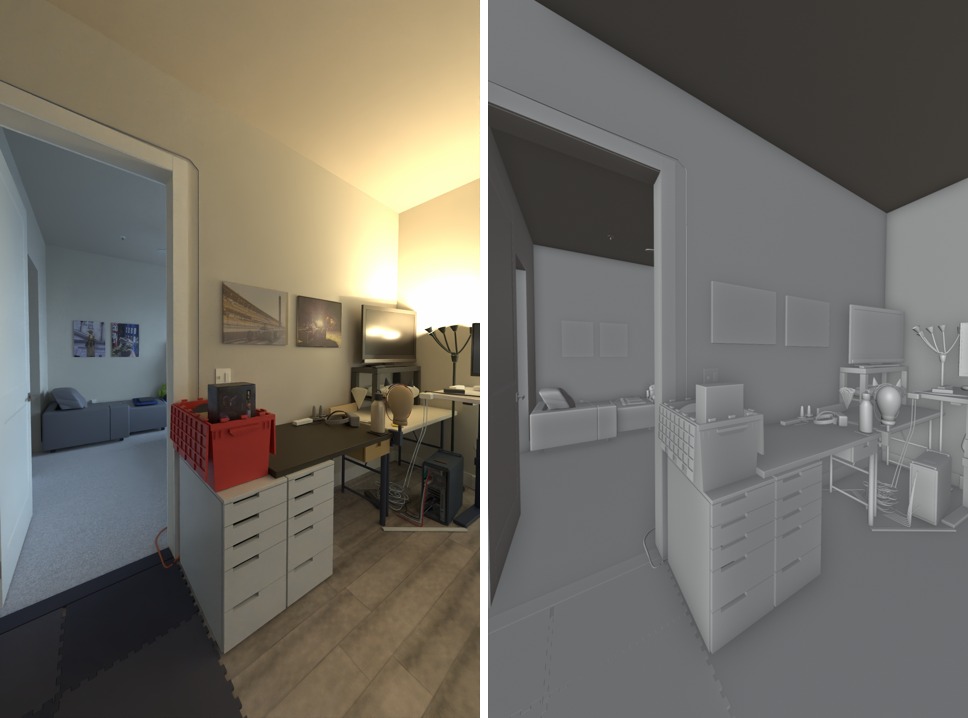}
\caption{Apartment view 0003: our rendering (left) and model view (right).}
\label{fig:supp_blend}
\end{figure}

The apartment scene of the teaser figure is available on the project page\footnote{\href{https://xupaya.github.io/dragent/\#files}{\texttt{xupaya.github.io/dragent}}} as the Blender file
\texttt{apartment\_export/apartment.blend} (Blender 5.2, Cycles; 583 objects, 692k triangles, 263 materials, 50 packed
textures at full resolution), next to the shape programs and material generators it was built from
(\texttt{apartment\_export/scene/}, \cref{sec:supp_tools}). The file is exported from exactly what our renderer
receives: world-space meshes with their UVs and shading normals, the OpenPBR materials mapped to Blender's Principled
BSDF, and the baked procedural and photo textures. Lamps are emissive meshes, the sky is a constant world color, and
the twelve capture cameras are included. \Cref{fig:supp_blend} shows one of them rendered by our method next to the
same camera in Blender's solid view, where every object is plain grey geometry; each object is a separate, editable
Blender object.

\end{document}